\documentclass[10pt,a4paper,authoryear]{nus-techreport}
\usepackage{float}
\usepackage{amsfonts,amsthm,bm}
\usepackage{multirow}
\usepackage{arydshln}
\usepackage{enumitem}
\usepackage{placeins}
\usepackage{algorithm}

\usepackage{algpseudocode}
\graphicspath{{figures/}}

\usepackage{flowppo-report}

\newcommand{\method}{\textup{\textsc{FlowPPO}}}

\newcommand{\E}{\mathbb{E}}
\newcommand{\R}{\mathbb{R}}
\newcommand{\clip}{\operatorname{clip}}
\newcommand{\yes}{$\checkmark$}
\newcommand{\no}{$\times$}
\newtheorem{proposition}{Proposition}

\definecolor{benchmarkblue}{RGB}{24,82,188}
\definecolor{benchmarkcyan}{RGB}{14,132,148}
\definecolor{benchmarkrow}{RGB}{232,240,252}
\newcommand{\flowppotable}{\textsf{\textbf{\textcolor{benchmarkblue}{Flow}\textcolor{benchmarkcyan}{PPO}}}}

\title{\texorpdfstring{\reportbalancedtitle{FlowPPO: Proximal Policy Optimization}{for \textcolor{reportSecondary}{Deterministic Flow Models}}}{FlowPPO: Proximal Policy Optimization for Deterministic Flow Models}}
\reportauthor[1]{Wei~Chow}
\reportauthor[2]{Xiongwei~Zhu}
\reportauthor[1]{Lingdong~Kong}
\reportauthor[1]{XiuYu~Zhang}
\reportauthor[3]{Jingxi~Duan}
\reportauthor[4]{Xian~Sun}
\reportauthornewline
\reportauthor[5]{Yingshuo~Wang}
\reportauthor[6]{Qinyi~Shen}
\reportauthor[1]{Alan~Liang}
\reportauthor[1]{Dongyue~Lu}
\reportauthor[7]{Yifei~Dong}
\reportauthornewline
\reportauthor[1]{Guian~Fang}
\reportauthor[8]{Shengqiong~Wu}
\reportauthor[1]{Jiayi~Lyu}
\reportauthor[1,\dagger]{Leigang~Qu}
\reportauthor[1]{Tat-Seng~Chua}

\reportaffiliation[1]{National University of Singapore}
\reportaffiliation[2]{Independent Researcher}
\reportaffiliation[3]{Nanyang Technological University}
\reportaffiliation[4]{Duke University}
\reportaffiliation[5]{University of California, Berkeley}
\reportaffiliation[6]{City University of Hong Kong}
\reportaffiliation[7]{University of Washington}
\reportaffiliation[8]{University of Oxford}
\reportaffiliation[\ensuremath{\dagger}]{\thinspace Corresponding author}

\makeatletter
\gdef\nr@resources{{\fontsize{10.5pt}{14pt}\selectfont\sffamily
  \preprinthomeicon\hspace{0.35em}\textcolor{black}{\textbf{Project Page:}}\hspace{0.4em}%
  \url{https://worldbench.github.io/FlowPPO/}\par\vspace{2pt}%
  \preprintgithubicon\hspace{0.35em}\textcolor{black}{\textbf{GitHub Repo:}}\hspace{0.4em}%
  \url{https://github.com/worldbench/FlowPPO}\par\vspace{2pt}%
  \preprinthficon\hspace{0.35em}\textcolor{black}{\textbf{Hugging Face:}}\hspace{0.4em}%
  \url{https://huggingface.co/WeiChow/FlowPPO}\par}}
\makeatother

\AtBeginDocument{\hypersetup{pdftitle={FlowPPO: Proximal Policy Optimization for Deterministic Flow Models}}}

\abstract{Reinforcement learning for diffusion and flow models adapts pretrained generators to human preferences while preserving fast deterministic ODE sampling.
Across reinforcement learning domains, Proximal Policy Optimization works reliably because clipped probability ratios reuse rollouts across stable updates without trajectory backpropagation.
However, likelihood ratio policy gradients require stochastic transition densities, whereas deterministic ODE trajectories lack transition probabilities and observe rewards only at the final image.
Existing methods bypass this by injecting rollout noise, backpropagating gradients across denoising steps, or fitting local targets, causing a mismatch between training and inference, heavy memory cost, or unverified trajectory shifts.
To resolve these bottlenecks, we propose \method{}, a deterministic alignment framework wrapping each clean latent prediction in a calibrated Gaussian surrogate for noiseless probability ratios.
Along the terminal reward gradient, \method{} evaluates symmetric forward continuations to verify downstream gains without generator backpropagation.
During optimization, coordinatewise dual clipping bounds outlier latent updates, while online microgroup synchronization refreshes early denoising states across shared parameters.
Across $15$ single reward and joint alignment tasks, \method{} consistently outperforms baselines, improving PickScore by up to $7.6\%$, lifting held out HPSv3 by up to $10.2\%$ over DiffusionOPSD v2, and exceeding three human wins per loss on PickScore specialists.
Wall clock comparisons under official configurations further show \method{} reaches baseline alignment threefold faster on SD3.5-M and cuts training compute by $68\%$ versus full batch regeneration.
Overall, \method{} offers a practical framework for optimizing deterministic flows without a critic.}

\begin{document}

\maketitle

\reportabstract

\begin{figure}[H]
\centering
\includegraphics[width=\textwidth]{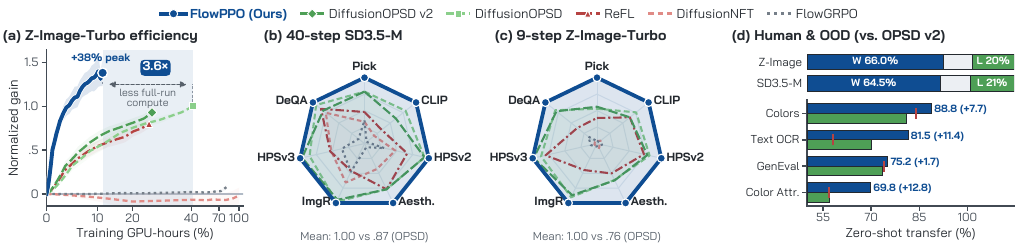}
\vspace{-0.28cm}
\caption{\textbf{Efficiency, cross backbone gains, and transfer for FlowPPO.} (a) Z-Image-Turbo four task normalized gain versus compute on a piecewise nonlinear horizontal scale, detailed in Appendix~\ref{app:source-aggregate}. (b,c) Specialist gains normalized from base to \method{} against runner up DiffusionOPSD. (d) PickScore specialist human preference and zero shot transfer versus DiffusionOPSD v2.}
\label{fig:main}
\vspace{-0.18cm}
\end{figure}

\section{Introduction}
\label{sec:intro}

Generative flow models achieve fast, high resolution visual synthesis by transporting noise to images along straight deterministic ODE trajectories~\citep{flowmatching2023,rectifiedflow2023,sd3_2024,zimage2025}.
Despite strong pretraining, generated images still struggle with complex spatial layouts, accurate visual text, and subtle human preferences~\citep{pickapic2023,refl2023,hpsv2_2023,hpsv3_2025}.
Reinforcement learning for diffusion and flow models is thus essential to steer pretrained generators toward human preferences while keeping fast ODE sampling.

Across reinforcement learning domains, Proximal Policy Optimization~\citep{ppo2017} works reliably because clipped probability ratios reuse each rollout across multiple stable updates without backpropagating through environment dynamics.
However, applying PPO directly to deterministic flow models faces a structural conflict.
Specifically, likelihood ratio policy gradients require \emph{stochastic} transition densities, whereas \emph{deterministic} ODE trajectories lack transition probabilities and observe rewards only at the final image.
Existing methods bypass this conflict via three strategies, each with a distinct bottleneck.
First, injecting random rollout noise creates artificial transition probabilities~\citep{ddpo2024,dpok2023,flowgrpo2025,dancegrpo2025}, but introduces a mismatch between training and inference and costly multisample exploration~\citep{mixgrpo2026,grpoguard2026}.
Second, backpropagating reward gradients preserves deterministic paths~\citep{draft2024}, yet storing intermediate flow activations incurs memory cost scaling with depth and resolution.
Finally, preference contrast~\citep{diffusionnft2025} and local fitting~\citep{diffusionopsd2026} skip backpropagation yet ignore trajectory shifts and risk reward hacking.

Resolving these bottlenecks along strictly deterministic trajectories requires addressing four coupled requirements across rollout and optimization.
First, we need \emph{noiseless probability ratios} around deterministic clean latent predictions, paired with a scale calibrated automatically across architectures.
Second, we need a \emph{reward informed search direction} with forward trajectory verification so candidate updates reflect true downstream reward gains.
Third, in high dimensional latent space, we must \emph{bound outlier latent updates} so extreme coordinates cannot dominate the policy ratio.
Fourth, because denoising steps share parameters, we must \emph{refresh early denoising states} without costly full batch regeneration.

To satisfy these four requirements, we propose \method{}, a deterministic alignment framework, illustrated in Figure~\ref{fig:flowppo-method}.
First, \method{} wraps each clean latent prediction in a denoiser calibrated Gaussian surrogate initialized once via Tweedie's identity~\citep{tweedie2011}, providing noiseless probability ratios without variance tuning.
Second, along the terminal reward gradient, \method{} evaluates symmetric forward continuations to verify downstream reward gains without backpropagating through the generator.
Third, \method{} applies coordinatewise dual clipping~\citep{ppo2017,dualclip2020} to bound extreme per dimension updates and stabilize multistep optimization.
Fourth, \method{} performs online microgroup synchronization, refreshing early denoising states across sequential prompt groups at low rollout cost.
As shown in Figure~\ref{fig:main}, across $15$ single reward and joint alignment tasks, \method{} improves PickScore by up to $7.6\%$, lifts held out HPSv3 by up to $10.2\%$ over DiffusionOPSD v2, and exceeds three human wins per loss on PickScore specialists.
Official wall clock comparisons show threefold faster convergence on SD3.5-M, and refresh ablations cut compute by $68\%$ versus full refresh.

We summarize our main contributions below.
\begin{itemize}[leftmargin=*,nosep,topsep=2pt]
\item We propose \method{}, unifying a Tweedie calibrated clean latent Gaussian surrogate, symmetric forward continuations, coordinatewise dual clipping, and online microgroup synchronization.
\item Across $15$ specialist and joint tasks on multistep and few step backbones, \method{} delivers consistent gains in rewards, compositional transfer, human preference, and efficiency.
\item Local update analysis and controlled ablations show how forward continuation verification, automatic scale calibration, coordinatewise dual clipping, and online state refresh govern alignment quality.
\end{itemize}

\section{Related Work}
\label{sec:related}

\noindent\textbf{Stochastic policy optimization for flows.}
Flow matching and rectified flows learn deterministic ODE transport paths~\citep{flowmatching2023,rectifiedflow2023,sd3_2024,zimage2025}, complementing diffusion samplers~\citep{ddpm2020,ddim2021,scoresde2021,edm2022,ldm2022,dit2023} and masked visual transformers~\citep{meissonic2025,editmgt2026,anyedit2025}.
Because likelihood ratio RL~\citep{trpo2015,ppo2017} requires stochastic transition densities, prior methods inject rollout noise in diffusion RL~\citep{ddpo2024,dpok2023,tdpor2024} and stochastic flow variants~\citep{flowgrpo2025,dancegrpo2025,mixgrpo2026,grpoguard2026,flowdppo2026,wang2026lambdagrpo}, introducing a mismatch between training and inference.
Neighbor GRPO perturbs initial noise via contrastive ratios~\citep{neighborgrpo2026}, whereas \method{} wraps clean latent predictions in a calibrated Gaussian surrogate along deterministic ODE paths.

\noindent\textbf{Reward backpropagation and local target fitting.}
Differentiable reward models expose image space gradients~\citep{clip2021,pickapic2023,refl2023,hpsv2_2023,hpsv3_2025,deqa2025}, enabling direct backpropagation across denoising steps at memory cost growing with flow solver depth and image resolution~\citep{draft2024,prabhudesai2023alignprop,vader2024,leapalign2026}.
To avoid generator backpropagation, DiffusionOPSD fits local self teacher targets along terminal reward gradients~\citep{diffusionopsd2026}, FDFO uses random finite differences~\citep{fdfo2026}, and Self-OPD ranks stochastic branches via ODE continuation~\citep{selfopd2026}.
Throughout our experiments, we refer to DiffusionOPSD's streamlined single branch, single step self teacher variant DiffusionOPSD$^*$ as DiffusionOPSD v2.
However, unverified local targets ignore downstream trajectory changes, whereas \method{} verifies downstream reward gains using two symmetric forward continuations.

\noindent\textbf{Preference and ratio based alignment objectives.}
Alternative approaches optimize pairwise or listwise preferences~\citep{dpo2023,diffusiondpo2024,diffusionrpo2024,densereward2024,capo2025,lair2026,tpo2025,d3po2024,dgpo2025}, variational bounds~\citep{elborl2026,pathspace2026}, advantage weighted regression~\citep{fpo2025,awm2025}, forward process preference contrast~\citep{diffusionnft2025}, score matching~\citep{zhu2025dspo,lee2026rsm}, or teacher distillation~\citep{danceopd2026,diffusionopd2026,flowopd2026,chow2026rethinkingopd}.
Under larger KL update budgets, quadratic and unclipped losses suffer second step restoring pull or reward hacking.
As detailed in Appendix~\ref{app:taxonomy}, \method{} instead combines coordinatewise dual clipping with online microgroup synchronization in a single online stage.

\section{Method}
\label{sec:method}
\begin{figure}[t]
\centering
\includegraphics[width=\linewidth]{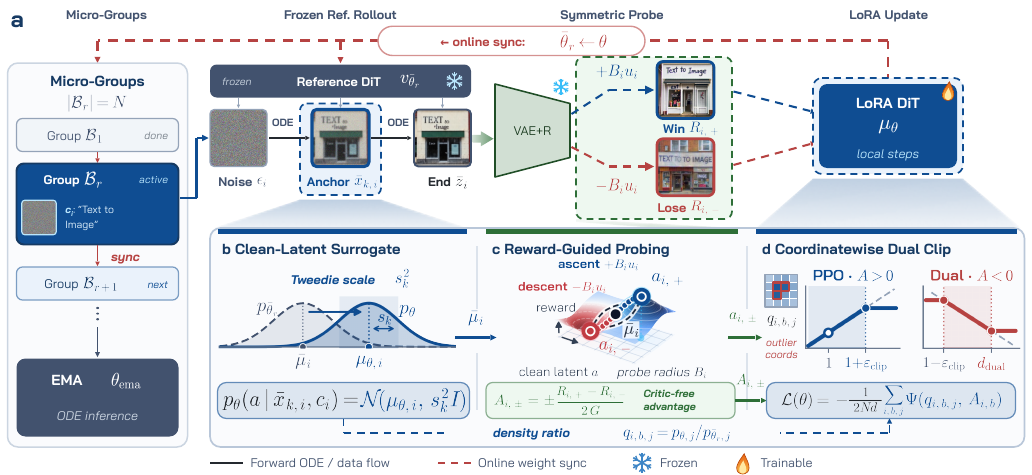}\par\vspace{-4pt}
\caption{\textbf{Overview of FlowPPO.} (a) Online microgroup loop partitioning prompt and noise batches into sequential groups $\mathcal{B}_r$ of size $N$, synchronizing reference weights $\bar{\theta}_r \leftarrow \theta$ after local LoRA updates while maintaining EMA weights $\theta_{\rm ema}$. (b) Tweedie calibrated clean latent Gaussian surrogate at anchor $\bar{x}_{k,i}$. (c) Symmetric reward guided forward continuations yielding critic free advantages without DiT backpropagation. (d) Coordinatewise PPO and dual clipping bounding outlier latent ratios in $\mathcal{L}(\theta)$.}
\label{fig:flowppo-method}
\vspace{-2pt}
\end{figure}

PPO~\citep{ppo2017} reuses each collected rollout across multiple stable optimizer steps by clipping probability ratios between updated and reference policies without trajectory backpropagation, while group relative advantage normalization~\citep{shao2024deepseekmath} further removes the need for a separate learned critic.
For flow matching models, avoiding backpropagation through the denoising chain eliminates storing intermediate transformer activations across ODE steps, keeping memory constant in depth and enabling scalable high resolution alignment on native deterministic ODE paths.
Bringing PPO to deterministic rectified flows, however, faces four concrete obstacles.
First, deterministic ODE transitions lack probability densities to form PPO log ratios.
Second, estimating action credit without backpropagating through the generator requires a reward aligned probe direction and verified downstream rewards.
Third, summing log ratios across tens of thousands of latent dimensions lets a few outlier coordinates saturate a joint ratio.
Fourth, shared network parameters across denoising steps cause cached early states to drift during local updates.
To resolve these obstacles under deterministic ODE sampling, Figure~\ref{fig:flowppo-method} overviews \method{}, combining a Tweedie calibrated surrogate in Section~\ref{sec:surrogate}, symmetric forward continuations in Section~\ref{sec:probing}, coordinatewise dual clipping in Section~\ref{sec:ppo-obj}, and online microgroup synchronization in Section~\ref{sec:trajectory}.

\subsection{Clean Latent Surrogate and Scale Initialization}
\label{sec:surrogate}
Given a conditioning prompt $c$, a rectified flow model defines the linear interpolant
\begin{equation}
 x_\sigma=(1-\sigma)x_0+\sigma\epsilon,\qquad
 \epsilon\sim\mathcal N(0,I),\quad 0<\sigma<1,
\end{equation}
with velocity network $v_\theta\simeq\epsilon-x_0$.
We write the one step clean latent prediction at noise level $\sigma$ as
\begin{equation}
 \mu_\theta(x_\sigma,\sigma,c)
 =x_\sigma-\sigma v_\theta(x_\sigma,\sigma,c).
 \label{eq:clean}
\end{equation}
This parameterization rewrites the deterministic Euler step toward $\sigma'<\sigma$ as an affine map of a candidate clean action $a\in\R^d$, written directly as
\begin{equation}
 x_{\sigma'}=\frac{\sigma'}{\sigma}x_\sigma+
 \left(1-\frac{\sigma'}{\sigma}\right)a,\qquad \sigma'<\sigma,
 \label{eq:action}
\end{equation}
which recovers the native ODE step when $a=\mu_\theta(x_\sigma,\sigma,c)$.

At reference parameters $\bar\theta$, let $\bar\tau=T_{\bar\theta}(c,\epsilon)$ denote the deterministic ODE trajectory.
At anchor step $k$, we cache the state $\bar x_k$, the clean latent prediction $\bar\mu=\mu_{\bar\theta}(\bar x_k,\sigma_k,c)$, the next state $\bar x_{k+1}$, and the final latent $\bar z$.
Perturbing the clean action to $a$ shifts the next state directly via
\begin{equation}
 x^a_{k+1}=\bar x_{k+1}+
 \left(1-\frac{\sigma_{k+1}}{\sigma_k}\right)(a-\bar\mu),
 \label{eq:anchored-action}
\end{equation}
reproducing $\bar x_{k+1}$ at $a=\bar\mu$.
Integrating the remaining deterministic Euler steps from $x^a_{k+1}$ defines the forward continuation map $F_{\bar\theta}(a)$, scored by $R(z,c)$ after VAE image decoding.

To compute log ratios for PPO clipping along deterministic paths, we wrap $\mu_\theta$ in a Gaussian surrogate:
\begin{equation}
 p_\theta(a\mid x_k,c)=\mathcal N(\mu_\theta(x_k,\sigma_k,c),s_k^2I).
 \label{eq:surrogate-policy}
\end{equation}
Here $p_\theta$ is used solely to define a PPO style clipped surrogate trust region during training while rollouts remain strictly deterministic.
Under the linear interpolant, Tweedie's covariance identity~\citep{tweedie2011} relates exact posterior clean covariance to the minimum mean square error denoiser Jacobian via $\operatorname{Cov}(x_0\mid x_\sigma,c)=\frac{\sigma^2}{1-\sigma}\nabla_{x_\sigma}\E[x_0\mid x_\sigma,c]$, as derived in Appendix~\ref{app:identity}.
We estimate the normalized Jacobian trace of $\mu_{\theta_0}$ over $M=32$ states with Hutchinson probes~\citep{hutchinson1989} $\xi_i\sim\mathcal N(0,I)$:
\begin{equation}
 \hat s_{i,k}^2=\frac{\sigma_k^2}{(1-\sigma_k)d}\,
 \xi_i^\top\nabla_x\mu_{\theta_0}(\bar x_{k,i},\sigma_k,c_i)\xi_i.
 \label{eq:tweedie-sk}
\end{equation}
Fixing $s_k^2=\operatorname{median}_{1\le i\le M}\max(\hat s_{i,k}^2,10^{-6})$ at initialization gives a tuning free scale across backbones, where clamping ensures positive variance and the median suppresses outliers.

\subsection{Symmetric Forward Continuations}
\label{sec:probing}
Estimating action credit in $\R^d$ requires both a reward aligned search direction and forward trajectory verification, namely running the remaining denoising steps from $k+1$ to the final image to measure true reward changes.
Simple alternatives fail in high dimensions.
Random perturbations suffer $O(1/\sqrt{d})$ directional signal decay, whereas unverified local targets ignore multistep ODE and VAE decoder curvature.
To avoid both issues, we probe $F_{\bar\theta}$ along the terminal reward gradient at the endpoint $\bar z_i$, defined by
\begin{equation}
 h_i=\nabla_zR(\bar z_i,c_i),\quad
 u_i=\frac{h_i}{\|h_i\|_2},\quad
 B_i=\rho\|\bar\mu_i\|_2,
\end{equation}
with $\rho=0.10$, where $h_i$ is the terminal reward gradient, $u_i$ its unit direction, and $B_i$ scales with $\|\bar\mu_i\|_2$, differentiating only through the frozen VAE decoder and reward model so inference stays evaluator free.

Along $u_i$, we construct symmetric antithetic actions $a_{i,b}=\bar\mu_i+bB_i u_i$ for $b\in\{-1,+1\}$.
Both branches have equal reference density under $p_{\bar\theta}$ and opposite score vectors $\nabla_{\mu}\log p_\theta(a_{i,b}\mid\bar x_{k,i},c_i)\big|_{\bar\mu_i}=\frac{bB_i}{s_k^2}u_i$.
Evaluating $F_{\bar\theta,i}(a_{i,+})$ and $F_{\bar\theta,i}(a_{i,-})$ yields
\begin{equation}
 g_i=\tfrac12\big[
 R(F_{\bar\theta,i}(a_{i,+}),c_i)
 -R(F_{\bar\theta,i}(a_{i,-}),c_i)\big].
 \label{eq:reward-difference}
\end{equation}
By the fundamental theorem of calculus, $g_i$ equals $B_i\langle\overline{\nabla}_\mu\widetilde R_i(\bar\mu_i;B_i,u_i),u_i\rangle$ for the path averaged gradient $\overline{\nabla}_\mu\widetilde R_i$ of $\widetilde R_i(\mu)=R(F_{\bar\theta,i}(\mu),c_i)$.
Thus $g_i$ verifies downstream trajectory curvature without backpropagating through the generator, keeping memory invariant to flow solver depth while staying on native ODE trajectories.
Normalizing $g_i$ across $N$ group prompts with $\varepsilon_{\rm rms}=10^{-8}$ gives critic free advantages
\begin{equation}
 G=\sqrt{\frac1N\sum_{i=1}^N g_i^2+\varepsilon_{\rm rms}},\qquad
 A_{i,b}=b\,g_i/G.
 \label{eq:advantage}
\end{equation}
This symmetric pair cancels additive baselines using only $2$ forward continuations per trajectory.

\subsection{Coordinatewise Dual Clipped Objective}
\label{sec:ppo-obj}
\begin{algorithm}[t]
\caption{\method{} training procedure.}
\label{alg:flowppo}
\begin{algorithmic}[1]
\Require Initial model $\theta_0$, fixed variances $s_k^2$, reward $R$
\State Initialize trainable LoRA~\citep{lora2022} parameters and exponential moving average weights $\theta_{\rm ema}$
\For{each iteration}
 \State Draw $128$ prompt and noise pairs and partition into $4$ groups $\{\mathcal B_r\}_{r=1}^4$ of $N=32$
 \For{each rollout group $r=1,\dots,4$}
  \State $\bar\theta_r\gets\theta$
  \State $\bar\tau_{r,i}\gets T_{\bar\theta_r}(c_i,\epsilon_i)$ for $i\in\mathcal B_r$
  \State Retain denoising state, clean prediction, next state, and final latent
  \State Evaluate symmetric forward continuations and $g_i$ using Eq.~\eqref{eq:reward-difference}
  \State Compute normalized advantages using Eq.~\eqref{eq:advantage}
  \For{two local optimizer steps}
   \State Update $\theta$ by Eq.~\eqref{eq:loss} with the rollout group data fixed
   \State Update $\theta_{\rm ema}$ after the optimizer step
  \EndFor
 \EndFor
\EndFor
\end{algorithmic}
\end{algorithm}
Within each rollout group, cached states $\bar x_{k,i}$, reference predictions $\bar\mu_i$, actions $a_{i,b}$, and advantages $A_{i,b}$ remain fixed across local updates.
Because $a_{i,\pm}$ are deterministic probes in $\R^d$, a joint $d$ dimensional ratio sums $d$ coordinate log ratios and lets a few outlier dimensions saturate the weight.
We therefore factorize $p_\theta(a\mid x_k,c)=\prod_{j=1}^d\mathcal N(a_j;\mu_{\theta,j},s_k^2)$ and clip each coordinate $j\in\{1,\dots,d\}$ independently.
The per coordinate log ratio between $\theta$ and $\bar\theta$ is given by
\begin{equation}
 \ell_{i,b,j}(\theta)=
 \frac{(a_{i,b,j}-\bar\mu_{i,j})^2-
 (a_{i,b,j}-\mu_\theta(\bar x_{k,i},\sigma_k,c_i)_j)^2}
 {2s_k^2},
 \label{eq:ratio}
\end{equation}
with marginal ratio $q_{i,b,j}(\theta)=\exp(\ell_{i,b,j}(\theta))$ and shorthand $\mu_{\theta,i}=\mu_\theta(\bar x_{k,i},\sigma_k,c_i)$.
To bound updates on both winning and losing branches, we combine PPO clipping~\citep{ppo2017} at $\varepsilon_{\rm clip}=0.25$ with dual clipping~\citep{dualclip2020} at $d_{\rm dual}=3$, written as
\begin{align}
 H(q,A)&=\min\{qA,\clip(q,1-\varepsilon_{\rm clip},
                                  1+\varepsilon_{\rm clip})A\},\\
 \Psi(q,A)&=
 \begin{cases}
   H(q,A),&A\geq0,\\
   \max\{H(q,A),d_{\rm dual}A\},&A<0,
 \end{cases}
\end{align}
and minimize the coordinatewise dual clipped loss
\begin{equation}
 \mathcal L(\theta)=-\frac{1}{2Nd}
       \sum_{i=1}^N\sum_{b\in\{-1,+1\}}\sum_{j=1}^d
       \Psi(q_{i,b,j}(\theta),A_{i,b}).
 \label{eq:loss}
\end{equation}

\begin{proposition}
\label{prop:local-ascent}
For any unit probe $u_i\in\R^d$, both branches remain unclipped on an open neighborhood of $\mu_{\theta,i}=\bar\mu_i$, where $\Psi(q_{i,+,j},A_{i,+})+\Psi(q_{i,-,j},A_{i,-})=2A_i\exp[-\delta_{i,j}^2/(2s_k^2)]\sinh(B_i u_{i,j}\delta_{i,j}/s_k^2)$ with $\delta_{i,j}=\mu_{\theta,i,j}-\bar\mu_{i,j}$ and $A_i=g_i/G$.
At $\mu_{\theta,i}=\bar\mu_i$, Equation~\eqref{eq:loss} has zero Hessian $\nabla^2_{\mu_{\theta,i}}\mathcal L(\theta)\big|_{\bar\mu_i}=0$ and initial ascent direction
\begin{equation}
 -\nabla_{\mu_{\theta,i}}\mathcal L(\theta)\Big|_{\mu_{\theta,i}=\bar\mu_i}
 =\frac{g_i B_i}{N G d s_k^2}\,u_i.
 \label{eq:local-ascent}
\end{equation}
This update has positive inner product $\frac{g_i^2}{NGds_k^2}>0$ with $\overline{\nabla}_\mu\widetilde R_i(\bar\mu_i;B_i,u_i)$ whenever $g_i\neq0$, and aligns strictly with $\nabla_\mu\widetilde R_i(\bar\mu_i)$ whenever the third directional derivative of $\widetilde R_i$ is bounded by $M_{3,i}$ with $|g_i|>\frac16 M_{3,i}B_i^3$.
For $\mu_{\theta,i}\neq\bar\mu_i$ with $g_i\neq 0$ and $\hat\delta_{i,j}=\operatorname{sign}(g_i u_{i,j})\delta_{i,j}$, any outlier coordinate satisfying $B_i^2u_{i,j}^2>2s_k^2\log(1+\varepsilon_{\rm clip})$ saturates both branches across $\hat\delta_{i,j}\in(\delta_{i,j}^{\rm sat},\delta_{i,j}^{\rm win,+})$, while dual clipping zeroes the negative branch under reverse drift $\hat\delta_{i,j}<0$ whenever $B_i^2u_{i,j}^2>2s_k^2\log d_{\rm dual}$ across $-\hat\delta_{i,j}\in(\delta_{i,j}^{\rm dual,-},\delta_{i,j}^{\rm dual,+})$, with closed form threshold formulas defined in Appendix~\ref{app:local}.
\end{proposition}
Proposition~\ref{prop:local-ascent}, proved in Appendix~\ref{app:local}, clarifies the role of the surrogate ratio: because $a_{i,\pm}$ are deterministic antithetic probes rather than stochastic draws from $p_{\bar\theta}$, $q_{i,b,j}$ acts as a PPO style clipped trust region ratio regulating coordinatewise displacement rather than a Monte Carlo importance sampling likelihood ratio.
Unlike quadratic weighted regression, such as MSE or AWR, its zero reference Hessian removes second step restoring pull while aligning step one with the verified continuation direction and selectively capping localized outlier coordinates in native VAE latent space.

\subsection{Online Microgroup Synchronization}
\label{sec:trajectory}
Because LoRA~\citep{lora2022} parameters $\theta$ are shared across all denoising steps, updating $\theta$ at step $k$ also changes velocity predictions along earlier steps $0,\dots,k-1$.
Repeated updates on cached states $\bar x_k$ thus cause fresh trajectories from noise to diverge, which we term \emph{prefix drift}.

To prevent prefix drift without full batch regeneration after every update, \method{} refreshes early denoising states via online microgroup synchronization in Algorithm~\ref{alg:flowppo}.
Each iteration splits $128$ \mbox{prompt and noise} pairs into $4$ sequential groups $\mathcal B_1,\dots,\mathcal B_4$ of $N=32$ pairs.
For each group, we synchronize $\bar\theta_r\gets\theta$, generate fresh ODE trajectories and forward continuation rewards, and perform $2$ local updates on Equation~\eqref{eq:loss}.
We place the anchor step $k$ in the late denoising steps where coarse layout is settled while semantic details remain malleable~\citep{sd3_2024,he2026tempflow}, verifying multistep continuations at $k=35$ on $40$ step SD3.5-M~\citep{stability2024sd35medium} and capturing terminal decoder evaluator curvature at $k=8$ on $9$ step Z-Image-Turbo~\citep{tongyi2025zimageturbo}, with anchor selection analysis and step ablations in Appendix~\ref{app:mechanism}.
Inference uses deterministic ODE sampling with $\theta_{\rm ema}$ at zero extra runtime overhead, uniting all four components into a critic free alignment loop faithful to native deterministic ODE generation.

\section{Experiments}
\label{sec:experiments}
\begin{table}[t]
\centering
\begingroup
\small
\renewcommand{\arraystretch}{0.95}
\setlength{\tabcolsep}{4.6pt}
\setlength{\aboverulesep}{0pt}
\setlength{\belowrulesep}{0pt}
\setlength{\extrarowheight}{0.6pt}
\newcommand{\tno}{\textcolor{black!32}{$\times$}}
\newcommand{\tyes}{\textcolor{TableNavy!85}{$\checkmark$}}
\newcommand{\tdash}{\textcolor{black!35}{--}}
\newcommand{\tplus}{\hspace{0.7em}\textcolor{black!40}{+}\hspace{0.25em}}
\newcommand{\tsec}[1]{\rowcolor{black!4}\multicolumn{10}{l}{\rule{0pt}{1.85ex}\rule[-0.45ex]{0pt}{0pt}\scriptsize\sffamily\bfseries\textcolor{black!68}{#1}}\\}
\newcommand{\tsecond}[1]{\underline{\smash{#1}}}
\resizebox{\textwidth}{!}{%
\begin{tabular}{lccrrrrrrr}
\toprule[1.0pt]
 & & & \multicolumn{7}{c}{\rule{0pt}{2.05ex}\rule[-0.45ex]{0pt}{0pt}\scriptsize\sffamily\bfseries\textcolor{TableNavy}{DRAWBENCH EVALUATION METRICS $\uparrow$}} \\
\arrayrulecolor{TableNavy!40}\cmidrule(lr){4-10}\arrayrulecolor{black}
\rowcolor{TableNavy!8}
\rule{0pt}{2.05ex}\rule[-0.65ex]{0pt}{0pt}\textbf{Model} & \textbf{Per metric} & \textbf{Iters} & \textbf{PickScore} & \textbf{CLIPScore} & \textbf{HPSv2.1} & \textbf{Aesthetic} & \textbf{ImageReward} & \textbf{HPSv3} & \textbf{DeQA} \\
\midrule[0.7pt]
\tsec{Reference Pretrained Models}
SDXL~\citep{sdxl2023}$^{\ddagger}$ & \tno & \tdash & 22.42 & 0.287 & 0.280 & 5.60 & 0.76 & 1.93 & 4.17 \\
SD3.5-L~\citep{stability2024sd35large}$^{\ddagger}$ & \tno & \tdash & 22.91 & 0.289 & 0.288 & 5.50 & 0.96 & 5.04 & 4.26 \\
FLUX.1-dev~\citep{flux2024}$^{\ddagger}$ & \tno & \tdash & 22.84 & 0.295 & 0.274 & 5.71 & 0.96 & 6.71 & 4.41 \\
\arrayrulecolor{black!25}\midrule[0.4pt]\arrayrulecolor{black}
\tsec{SD3.5-M, 40 Steps, 512\textsuperscript{2}: Single Checkpoint \& Joint Alignment}
SD3.5-M w/o CFG~\citep{stability2024sd35medium}$^{\ddagger}$ & \tno & \tdash & 20.51 & 0.237 & 0.204 & 5.13 & $-0.58$ & $-6.47$ & 3.30 \\
\tplus CFG~\citep{cfg2022}$^{\ddagger}$ & \tno & \tdash & 22.34 & 0.285 & 0.279 & 5.36 & 0.85 & 2.69 & 4.04 \\
\tplus FlowGRPO GenEval~\citep{flowgrpo2025}$^{\ddagger}$ & \tno & $>5$k & 22.51 & 0.293 & 0.274 & 5.32 & 1.06 & 2.65 & 4.01 \\
\tplus FlowGRPO OCR~\citep{flowgrpo2025}$^{\ddagger}$ & \tno & 2k & 22.41 & 0.290 & 0.280 & 5.32 & 0.95 & 2.67 & 4.06 \\
\tplus FlowGRPO PickScore~\citep{flowgrpo2025}$^{\ddagger}$ & \tno & 4k & 23.50 & 0.280 & 0.316 & 5.90 & 1.29 & 7.08 & 4.15 \\
\tplus DiffusionNFT~\citep{diffusionnft2025}$^{\ddagger}$ & \tno & 1.7k & 23.80 & 0.293 & 0.331 & 6.01 & 1.49 & 7.48 & 4.34 \\
\tplus DiffusionNFT~\citep{diffusionnft2025} & \tno & 300 & 23.62 & 0.294 & 0.340 & 6.02 & 1.45 & 8.36 & 4.32 \\
\tplus DiffusionOPSD~\citep{diffusionopsd2026} & \tno & 300 & \tsecond{25.51} & \tsecond{0.333} & \tsecond{0.389} & \tsecond{6.03} & 1.51 & 9.41 & \tsecond{4.40} \\
\tplus DiffusionOPSD v2~\citep{diffusionopsd2026} & \tno & 300 & 25.42 & 0.332 & 0.386 & 6.02 & \tsecond{1.55} & \tsecond{13.04} & 4.38 \\
\rowcolor{benchmarkrow}
\tplus \flowppotable{} & \tno & 300 & \textbf{25.87} & \textbf{0.342} & \textbf{0.401} & \textbf{6.18} & \textbf{1.58} & \textbf{13.46} & \textbf{4.52} \\
\arrayrulecolor{black!20}\midrule[0.35pt]\arrayrulecolor{black}
\tplus DanceOPD~\citep{danceopd2026}$^{\dagger}$ & \tno & 300 & 23.06 & 0.272 & 0.322 & 5.98 & 1.23 & 7.24 & 4.34 \\
\tplus DiffusionOPD~\citep{diffusionopd2026}$^{\dagger}$ & \tno & 300 & 23.05 & 0.269 & 0.322 & 6.04 & 1.23 & 7.39 & 4.34 \\
\tplus FlowOPD~\citep{flowopd2026}$^{\dagger}$ & \tno & 300 & 22.62 & 0.263 & 0.300 & 5.98 & 0.92 & 5.00 & 4.20 \\
\arrayrulecolor{black!25}\midrule[0.4pt]\arrayrulecolor{black}
\tsec{SD3.5-M, 40 Steps, 512\textsuperscript{2}: Single Reward Specialists}
\tplus ReFL~\citep{refl2023} & \tyes & 100 & 23.92 & 0.308 & 0.358 & \tsecond{12.09} & 1.28 & 9.33 & 4.85 \\
\tplus DiffusionNFT~\citep{diffusionnft2025} & \tyes & 100 & 23.43 & 0.298 & 0.336 & 9.11 & 1.46 & 9.14 & 4.76 \\
\tplus DiffusionOPSD~\citep{diffusionopsd2026} & \tyes & 100 & \tsecond{24.94} & \tsecond{0.340} & \tsecond{0.390} & 12.08 & \tsecond{1.76} & 13.34 & \tsecond{4.94} \\
\tplus DiffusionOPSD v2~\citep{diffusionopsd2026} & \tyes & 100 & \tsecond{24.94} & 0.327 & \tsecond{0.390} & \tsecond{12.09} & 1.73 & \tsecond{14.79} & 4.81 \\
\rowcolor{benchmarkrow}
\tplus \flowppotable{} & \tyes & 100 & \textbf{25.64} & \textbf{0.354} & \textbf{0.398} & \textbf{14.10} & \textbf{1.78} & \textbf{15.16} & \textbf{5.00} \\
\arrayrulecolor{black!25}\midrule[0.4pt]\arrayrulecolor{black}
\tsec{Z-Image-Turbo, 9 Steps, 1024\textsuperscript{2}: Single Reward Specialists}
Z-Image-Turbo~\citep{tongyi2025zimageturbo} & \tno & \tdash & 22.86 & 0.276 & 0.296 & 5.41 & 0.96 & 6.19 & 4.44 \\
\tplus FlowGRPO~\citep{flowgrpo2025} & \tyes & 100 & 22.96 & 0.275 & 0.305 & 5.46 & 1.01 & 7.11 & 4.51 \\
\tplus ReFL~\citep{refl2023} & \tyes & 100 & 24.54 & 0.313 & 0.380 & 9.79 & 1.37 & 13.77 & 4.60 \\
\tplus DiffusionNFT~\citep{diffusionnft2025} & \tyes & 100 & 22.28 & 0.280 & 0.277 & 6.07 & 0.58 & 1.58 & 3.37 \\
\tplus DiffusionOPSD~\citep{diffusionopsd2026} & \tyes & 100 & 25.15 & \tsecond{0.320} & \tsecond{0.390} & 10.74 & \tsecond{1.79} & 14.44 & \tsecond{4.78} \\
\tplus DiffusionOPSD v2~\citep{diffusionopsd2026} & \tyes & 100 & \tsecond{25.28} & 0.313 & 0.386 & \tsecond{10.80} & 1.76 & \tsecond{15.51} & 4.77 \\
\rowcolor{benchmarkrow}
\tplus \flowppotable{} & \tyes & 100 & \textbf{27.19} & \textbf{0.334} & \textbf{0.411} & \textbf{14.12} & \textbf{1.88} & \textbf{15.67} & \textbf{4.86} \\
\bottomrule[1.0pt]
\end{tabular}%
}
\endgroup
\caption{\textbf{Main results on DrawBench.} \no{} uses one checkpoint, \yes{} per metric specialists, and \method{} is CFG free. $^{\ddagger}$ follow~\citet{diffusionopsd2026}, $^{\dagger}$ are unranked, bold and underline mark top two, and Figure~\ref{fig:generalization-human} checks transfer.}
\label{tab:published-main}
\vspace{-4pt}
\end{table}

Section~\ref{sec:main15} introduces our experimental setup, followed by three main findings.
In Section~\ref{sec:main-results}, \method{} consistently outperforms all baselines in alignment quality, wall clock efficiency, zero shot transfer, and human preference.
In Section~\ref{sec:trajectory-results}, online microgroup synchronization suppresses prefix drift and matches full batch regeneration at substantially lower compute.
In Section~\ref{sec:mechanism}, controlled ablations confirm that verified continuations, Tweedie scale calibration, and coordinatewise dual clipping are each essential for stability and superior KL efficiency.

\subsection{Experimental Setup}
\label{sec:main15}
We evaluate \method{} on two rectified flow backbones spanning distinct step budgets and image resolutions, namely $40$ step SD3.5-M~\citep{stability2024sd35medium} at $512^2$ and $9$ step distilled Z-Image-Turbo~\citep{tongyi2025zimageturbo} at $1024^2$.
Our benchmark covers $7$ reward evaluators, including PickScore~\citep{pickapic2023}, CLIPScore~\citep{clip2021,clipscore2021}, HPSv2.1~\citep{hpsv2_2023}, Aesthetic, ImageReward~\citep{refl2023}, HPSv3~\citep{hpsv3_2025}, and DeQA~\citep{deqa2025}.
We train $7$ single reward specialists per backbone for $100$ iterations and $1$ joint multi reward SD3.5-M model for $300$ iterations, giving $15$ alignment tasks in total.
All runs optimize rank $32$ LoRA adapters with AdamW~\citep{adamw2019} on $8$ A100 GPUs, with \method{} partitioning each iteration into $4$ microgroups of $32$ prompts.
All baselines align with their official configurations and the shared benchmark protocol of~\citet{diffusionopsd2026}; \method{} fixes hyperparameters on a validation split and evaluates EMA weights on $1{,}000$ DrawBench images~\citep{drawbench2022}, as detailed in Appendix~\ref{app:protocol}.

\subsection{Main Results}
\label{sec:main-results}
\begin{figure}[t]
\centering
\includegraphics[width=\textwidth]{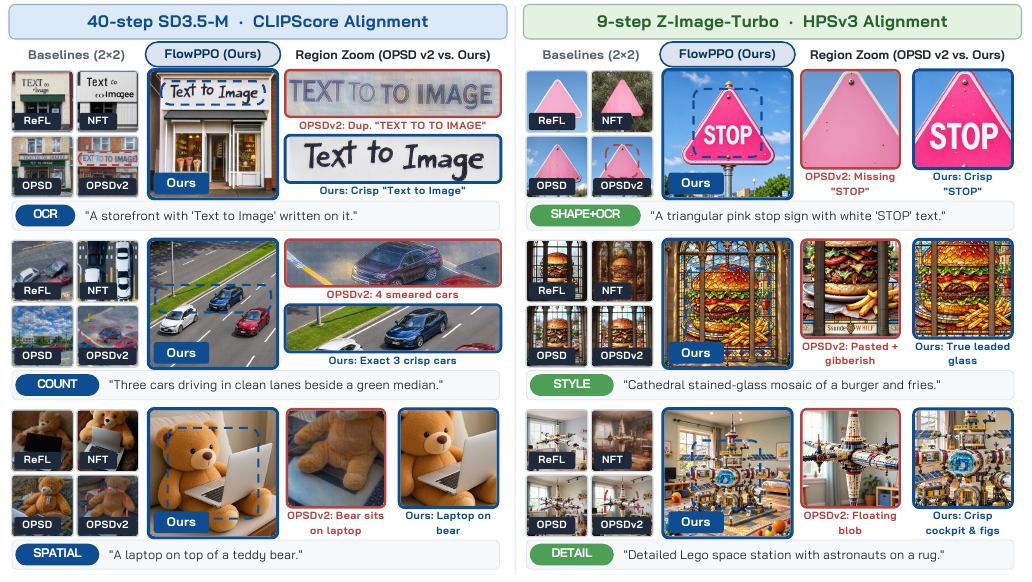}\par\vspace{-4pt}
\caption{\textbf{Qualitative comparisons on DrawBench.} CLIPScore specialists on SD3.5-M and HPSv3 specialists on Z-Image-Turbo, pairing baseline grids with \method{} generations and zoomed detail crops.}
\label{fig:qualitative-main-one}
\vspace{-2pt}
\end{figure}
\begin{figure}[t]
\centering
\includegraphics[width=\textwidth]{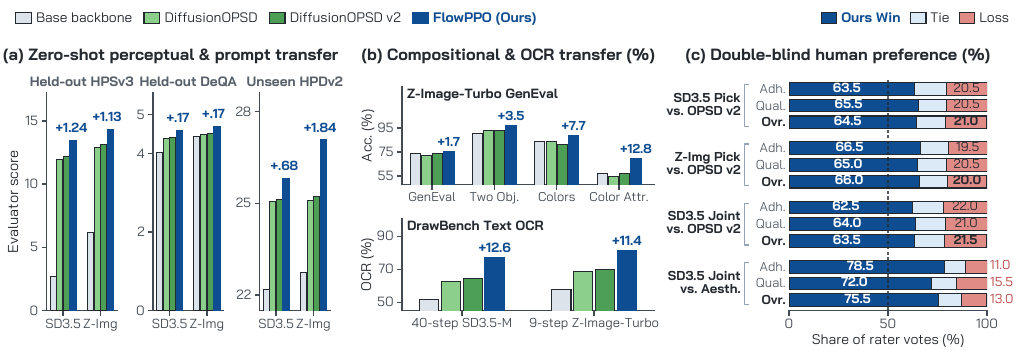}\par\vspace{-4pt}
\caption{\textbf{Zero shot transfer and human preference.} (a) PickScore specialists evaluated on held out perceptual metrics and unseen HPDv2 prompts. (b) Zero shot Z-Image-Turbo GenEval overall and highlighted subtasks above DrawBench OCR accuracy. (c) Double blind human evaluation across prompt adherence, visual quality, and overall preference.}
\label{fig:generalization-human}
\end{figure}

Figure~\ref{fig:main} and Table~\ref{tab:published-main} compare \method{} against competitive baselines across random rollout noise~\citep{flowgrpo2025}, reward backpropagation~\citep{refl2023}, forward process preference contrast~\citep{diffusionnft2025}, teacher distillation~\citep{danceopd2026,diffusionopd2026,flowopd2026}, and local target fitting~\citep{diffusionopsd2026}.
Across all $15$ specialist and joint alignment tasks, \method{} achieves the highest score on every metric without rollout noise or generator backpropagation.
Relative to the strongest baseline in each block, \method{} improves PickScore by $2.8\%$ on SD3.5-M and $7.6\%$ on Z-Image-Turbo, while raising CLIPScore by up to $4.4\%$, HPSv2.1 by up to $5.4\%$, and held out HPSv3 by up to $10.2\%$ in Figure~\ref{fig:generalization-human}(a).
Within PickScore's narrow range, these correspond to $27\%$ and $79\%$ larger alignment gains above the guided SD3.5-M base and the Z-Image-Turbo base.
On step distilled Z-Image-Turbo, DiffusionNFT drops below the base under its official configuration, consistent with prior benchmark reports~\citep{diffusionopsd2026,diffusionopsd2026web} on compressed few step schedules.
Figure~\ref{fig:qualitative-main-one} confirms sharper text rendering, faithful object composition, and richer visual detail.

\noindent\textbf{Wall clock efficiency and seed repeatability.}
By avoiding generator backpropagation and verifying each state with two deterministic continuations, \method{} substantially lowers wall clock training cost across both resolutions.
On $40$ step SD3.5-M, \method{} matches the final PickScore of DiffusionOPSD v2 in $5.95$ GPU hours for a threefold wall clock speedup and finishes $100$ iterations in $11.45$ GPU hours, using threefold less compute than DiffusionOPSD and over fourfold less than DiffusionNFT and ReFL.
On $9$ step $1024^2$ Z-Image-Turbo, \method{} completes $100$ PickScore iterations in $54.20$ GPU hours, reducing training compute by $49\%$ relative to DiffusionOPSD v2 for a twofold speedup, $67\%$ relative to DiffusionOPSD reaching PickScore convergence $3.1$ times faster and four task normalized convergence $3.6$ times faster in Figure~\ref{fig:main}(a) and Appendix~\ref{app:source-aggregate}, and $87\%$ relative to DiffusionNFT running $7.5$ times faster, as detailed in Appendix~\ref{app:taxonomy}.
Even under an identical codebase and fresh $12{,}800$ trajectory harness, \method{} surpasses same harness DiffusionOPSD v2 by $2.2\%\pm0.4\%$ in PickScore while matching its peak $1.46$ times faster with $32\%$ fewer DiT evaluations, compared with $38\%$ fewer under official configurations in Appendix~\ref{app:taxonomy}.
Across $3$ seeds with $200$ prompt cluster bootstraps in Figure~\ref{fig:repeatability-regen}(a), \method{} retains paired PickScore gains of $2.8\%\pm0.4\%$ on SD3.5-M and $7.6\%\pm0.5\%$ on Z-Image-Turbo.

\noindent\textbf{Zero shot transfer and human evaluation.}
Optimizing a single scalar proxy risks inflating target scores through visual artifacts, making held out evaluators, compositional detectors, and blind human studies essential checks against reward hacking~\citep{hong2026rewardhacking}.
In Figure~\ref{fig:generalization-human}(a), PickScore aligned \method{} transfers cleanly to held out perceptual metrics and $500$ disjoint HPDv2 test prompts, improving HPSv3 by $10.2\%$ on SD3.5-M and $8.6\%$ on Z-Image-Turbo over DiffusionOPSD v2 while surpassing it by $2.7\%$ and $7.3\%$ in PickScore on unseen prompts.
Across nondifferentiable object detection and text recognition benchmarks in Figure~\ref{fig:generalization-human}(b), \method{} is the only aligned Z-Image-Turbo model to surpass the $74.1\%$ base on overall GenEval~\citep{geneval2023} accuracy, reaching $75.2\%$ and exceeding DiffusionOPSD v2 at $73.5\%$ by $1.7$ percentage points.
Relative to DiffusionOPSD v2, this lead stems from gains of $3.5$, $7.7$, and $12.8$ percentage points on two object, color, and color attribution subtasks, plus DrawBench OCR gains of $12.6$ and $11.4$ percentage points on SD3.5-M and Z-Image-Turbo.
Blinded human evaluations across $200$ DrawBench prompts with $3$ independent raters per pair, all holding STEM bachelor's degrees, yield Fleiss' $\kappa\ge 0.66$ in Figure~\ref{fig:generalization-human}(c) and confirm consistent human preference.
On PickScore specialists, human raters prefer \method{} over DiffusionOPSD v2 with $64.5\%$ overall wins versus $21.0\%$ losses on SD3.5-M and $66.0\%$ wins versus $20.0\%$ losses on Z-Image-Turbo, exceeding three wins per loss across adherence and visual quality.
Under $300$ iteration joint alignment, \method{} defeats DiffusionOPSD v2 on all axes and beats the Aesthetic specialist with $78.5\%$ adherence and $75.5\%$ overall wins, preventing single proxy oversaturation and confirming genuine alignment.

\subsection{Prefix Drift and Refresh Efficiency}
\label{sec:trajectory-results}
\begin{figure}[t]
\centering
\includegraphics[width=\textwidth]{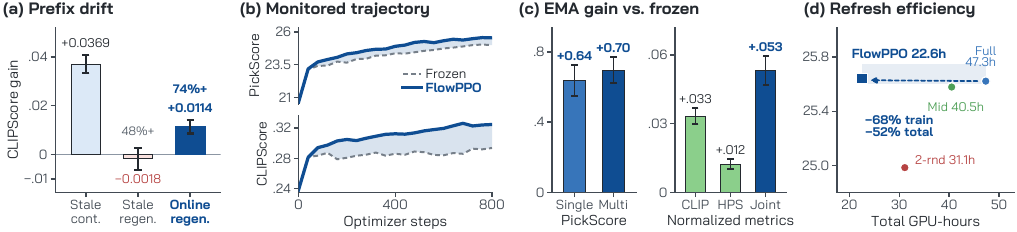}\par\vspace{-4pt}
\caption{\textbf{Prefix drift and refresh efficiency on SD3.5-M.} (a) Cached vs.\ full regeneration. (b) PickScore and CLIPScore curves. (c) Gains over frozen prefixes. (d) Cost and quality across schedules.}
\label{fig:prefix-trajectory}
\vspace{-3pt}
\end{figure}
Because LoRA parameters are shared across all denoising steps, repeated updates on cached states induce prefix drift when regenerating from pure noise.
In Figure~\ref{fig:prefix-trajectory}(a) and Figures~\ref{fig:repeatability-regen}(b) and~\ref{fig:repeatability-regen}(c), frozen $8$ step rounds improve cached continuations yet degrade full ODE regeneration with near zero rank correlation $r=0.09$ against local action gains.
Partitioning the same update budget into $4$ two step online microgroups lifts the positive regeneration rate by $25.8$ percentage points on CLIPScore and restores Spearman rank correlation to at least $0.63$ across both backbones.
Refreshing early denoising states throughout training converts this step level consistency into sustained downstream gains.
At matched optimizer step budgets over $100$ iterations, Figures~\ref{fig:prefix-trajectory}(b) and~\ref{fig:prefix-trajectory}(c) show that online microgroup synchronization improves DrawBench PickScore by up to $2.8\%$ and CLIPScore by $10.4\%$ over frozen prefix training, while matched pure training GPU hour gains appear in Appendix~\ref{app:trajectory-numerical}.

Online microgroup synchronization matches full batch regeneration without recomputing trajectories after every local update pair.
As shown in Figure~\ref{fig:prefix-trajectory}(d), microgroup synchronization preserves full regeneration PickScore while reducing training compute by $68\%$ and end to end runtime by $52\%$.
Coarser schedules either lose alignment when rounds are halved or save little compute at midpoint.

\subsection{Mechanism and Objective Ablations}
\label{sec:mechanism}
\begin{figure}[t]
\centering
\includegraphics[width=\textwidth]{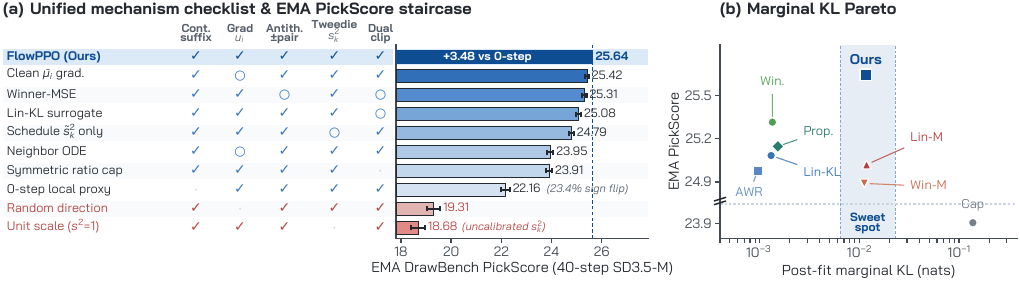}\par\vspace{-4pt}
\caption{\textbf{Mechanism ablations and marginal KL Pareto frontier on SD3.5-M.} (a) Component checklist and EMA PickScore staircase across ablations. (b) EMA PickScore versus post fit marginal surrogate KL.}
\label{fig:ablation-mechanism}
\end{figure}
\noindent\textbf{Surrogate objectives and Pareto frontier.}
Holding candidate probes, forward continuations, and online refresh fixed, our coordinatewise dual clipped objective consistently outperforms MSE target regression, linear KL, and advantage weighted baselines.
In the single component ablations of Figure~\ref{fig:ablation-mechanism}(a) and the sweeps in Appendix~\ref{app:matched}, \method{} surpasses continuation winner MSE by $1.3\%$ and linear KL by $2.2\%$ at default $\lambda$, staying at least $1.1\%$ ahead across all sweeps.
Zeroing the reference Hessian removes second step restoring pull and supports larger productive updates inside the KL sweet spot without reward hacking.
In Figure~\ref{fig:ablation-mechanism}(b), matching \method{}'s marginal KL step with MSE or linear KL lowers PickScore and drops held out HPSv3 by up to $18.5\%$.
Ratio clipping thus advances the KL frontier.

\noindent\textbf{Proposal direction and continuation horizon.}
Effective probing in high dimensional latent space requires terminal reward gradients paired with symmetric forward continuations.
Replacing terminal gradients in Figure~\ref{fig:ablation-mechanism}(a) with initial noise neighbors~\citep{neighborgrpo2026} or random directions~\citep{fdfo2026} dilutes directional signal and reduces PickScore by up to $24.7\%$.
Meanwhile, finite radius VAE decoding and nonlinear DiT transport invert the zero step local proxy on $23.4\%$ of SD3.5-M trajectories at $k=35$ and $18.7\%$ of Z-Image-Turbo trajectories at $k=8$.
Replacing forward continuation verification with this zero step local proxy drops SD3.5-M PickScore by $13.6\%$ to $22.16$, below CFG guided SD3.5-M at $22.34$ with severe texture degradation; even with one step Euler Jacobian projection, it still lowers PickScore by $7.0\%$ on SD3.5-M and $9.5\%$ on Z-Image-Turbo, detailed in Appendix~\ref{app:mechanism}.

\noindent\textbf{Variance calibration and schedule sensitivity.}
\begin{figure}[t]
\centering
\includegraphics[width=\textwidth]{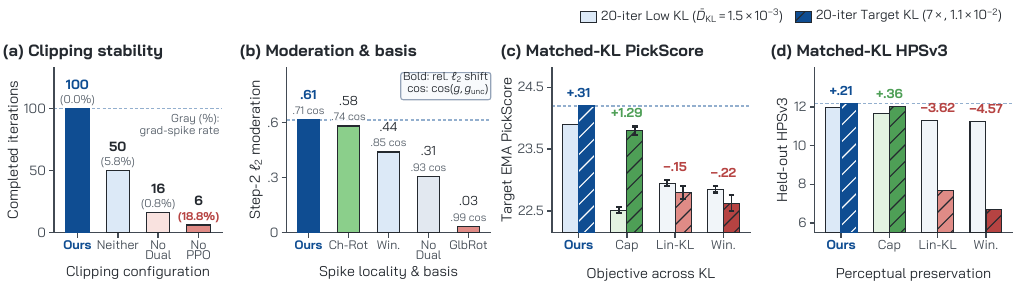}\par\vspace{-4pt}
\caption{\textbf{Clipping stability, basis locality, and matched KL scaling on SD3.5-M.} (a) Completion and spike rates over $100$ iterations. (b) Moderation and cosine alignment across bases. (c,d) $20$ iteration matched KL sweeps at low $\bar D_{\rm KL}=1.5\times 10^{-3}$ versus target $7\times$ $\bar D_{\rm KL}=1.1\times 10^{-2}$ budgets.}
\label{fig:ablation-clipping}
\vspace{-4pt}
\end{figure}
Initial Tweedie scale calibration aligns the coordinatewise clipping threshold across architectures and latent dimensions without variance search.
In Figure~\ref{fig:ablation-mechanism}(a), automatic calibration matches a grid searched variance within $0.1\%$, whereas uncalibrated unit variance at $s^2=1$ leaves clipping inactive, reducing PickScore by $27.1\%$ at the default learning rate and still dropping PickScore by $5.7\%$ with $0.00\%$ second step saturation even after scaling the learning rate by $33$, as detailed in Appendix~\ref{app:mechanism}.
Alignment quality remains stable within $0.3\%$ across late denoising anchors on both backbones, degrading only at early anchors or extreme radii.

\noindent\textbf{Clipping stability, latent basis, and matched KL scaling.}
Both upper PPO clipping on winning branches and dual clip flooring on losing branches are critical to prevent ratio explosion across local steps.
Figures~\ref{fig:ablation-clipping}(a) and~\ref{fig:ablation-clipping}(b) show removing either boundary causes early divergence, faster than removing both because single sided clipping breaks antisymmetric balance and leaves the exponential branch unopposed, whereas \method{} eliminates spikes by capping the top $0.25\%$ outlier ratios.
Across the SD3.5-M VAE grid, $81.4\%$ of clipped coordinates concentrate within the top $15\%$ high contrast foreground contours, providing localized spatial regulation that persists under per pixel channel rotation yet vanishes under global orthogonal mixing.
In the $20$ iteration controlled matched KL sweeps of Figures~\ref{fig:ablation-clipping}(c,d), scaling the per update KL budget sevenfold into \method{}'s target regime further improves target and held out metrics under \method{}, whereas unclipped MSE and linear KL drop up to $40.5\%$ on held out HPSv3.

\section{Conclusion}
\label{sec:conclusion}
We presented \method{}, a deterministic alignment framework adapting flow models to human preferences while preserving fast ODE sampling.
\method{} combines a Tweedie calibrated clean latent Gaussian surrogate for noiseless ratios, terminal gradient symmetric forward continuations for verified downstream rewards without generator backpropagation, coordinatewise dual clipping against outlier updates, and online microgroup synchronization to refresh early denoising states.
Across $15$ specialist and joint tasks on multistep and few step backbones, \method{} improves PickScore by up to $7.6\%$, lifts held out HPSv3 by up to $10.2\%$ over DiffusionOPSD v2, exceeds three human wins per loss on PickScore specialists, converges threefold faster on SD3.5-M, and cuts training compute by $68\%$ versus full batch regeneration.
Overall, \method{} offers a practical paradigm for optimizing deterministic flows without a critic.

\noindent\textbf{Limitations.}
Computing $u_i$ relies on terminal gradients through the frozen VAE decoder and reward model; extending \method{} to black box verifiers and video flows remains future work.

\FloatBarrier
\clearpage

\appendix
\raggedbottom
\suppressfloats[t]

\begingroup
\setcounter{tocdepth}{2}
\section*{Appendix Contents}
\makeatletter
\@starttoc{atoc}
\makeatother
\endgroup
\vspace{0.35cm}

\begingroup
\let\appendixaddcontentsline\addcontentsline
\renewcommand{\addcontentsline}[3]{\ifstrequal{#1}{toc}{\appendixaddcontentsline{atoc}{#2}{#3}}{\appendixaddcontentsline{#1}{#2}{#3}}}
\section{Extended Evaluation}
\label{app:main15}
\begin{figure}[t]
\centering
\includegraphics[width=\textwidth]{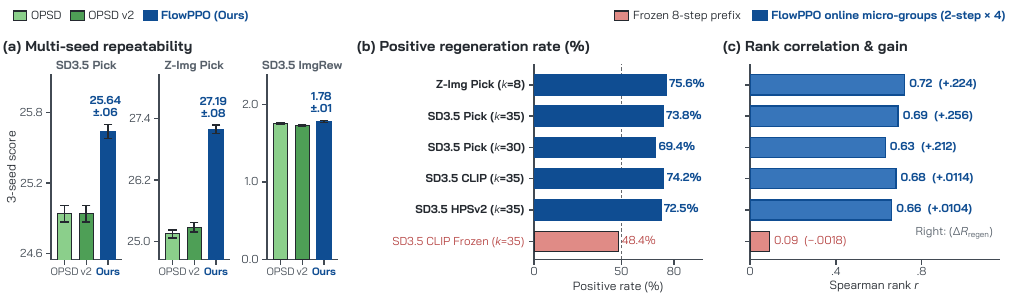}\par\vspace{-4pt}
\caption{\textbf{Multiseed repeatability and full regeneration diagnostics.} (a) Mean and standard deviation across $3$ seeds. (b) Positive regeneration rate across refresh schedules and backbones. (c) Spearman correlation with local gain and mean regeneration gain.}
\label{fig:repeatability-regen}
\vspace{-2pt}
\end{figure}
All benchmark, ablation, and qualitative runs score EMA weights on the shared $1{,}000$ image DrawBench suite, with zero shot compositional transfer evaluated on $500$ disjoint HPDv2 prompts and $553$ GenEval~\citep{geneval2023} prompts using $4$ draws each and the official Mask2Former Swin-S detector.
Figure~\ref{fig:repeatability-regen} summarizes multiseed repeatability, human evaluation, and prefix drift diagnostics.

\subsection{Repeatability and Human Study}
\label{app:repeatability}
Automated reward models capture distinct aspects of visual quality and alignment~\citep{wang2025unified}, yet single proxy optimization can inflate target scores despite visual artifacts~\citep{hong2026rewardhacking}, motivating broader evaluation across compositional~\citep{huang2023t2icompbench,kamath2025geneval2}, physical world and agent~\citep{physbench2025,rao2026dualexam}, and 3D video consistency~\citep{lu2026orbia} benchmarks.
Because $5$ DrawBench draws share each prompt, we compute $200$ prompt cluster paired bootstrap intervals~\citep{agarwal2021,colas2018} over $10{,}000$ resamples alongside $3$ independent training seeds in Figure~\ref{fig:repeatability-regen}(a) varying prompt order, initial noise $\epsilon\sim\mathcal N(0,I)$, and Hutchinson probes.
Across every seed, \method{} keeps its PickScore lead over DiffusionOPSD v2 with tight $95\%$ bootstrap margins of $0.4\%$ on SD3.5-M and $0.5\%$ on Z-Image-Turbo and beats DiffusionOPSD on ImageReward; Figures~\ref{fig:ablation-mechanism} and~\ref{fig:ablation-clipping} also report cluster bootstrap bars.

For the blinded human study in Figure~\ref{fig:generalization-human}(c), we sample the first fixed seed draw per DrawBench prompt across $200$ pairs with randomized left and right ordering.
Three blinded raters holding STEM bachelor's degrees score each pair on prompt adherence, visual quality, and overall preference with $0$ excluded pairs, majority voting, and Fleiss' $\kappa\in[0.66,0.71]$.
On PickScore specialists, \method{} achieves $64.5\%\pm 6.6\%$ overall wins on SD3.5-M and $66.0\%\pm 6.5\%$ on Z-Image-Turbo over DiffusionOPSD v2 under Wilson $95\%$ confidence intervals, plus $67.0\%$ over DiffusionOPSD; under joint alignment, it beats DiffusionOPSD v2 on all axes and surpasses the Aesthetic specialist in adherence and visual quality.

\subsection{Prefix Drift Diagnostics}
\label{app:trajectory-numerical}
Holding fresh image and optimizer budgets fixed across $8$ commits and $128$ prompts, Figures~\ref{fig:prefix-trajectory}(a) and~\ref{fig:repeatability-regen}(b,c) compare cached continuation improvements against true full ODE regeneration from noise.
Frozen $8$ step rounds inflate cached CLIPScore continuations while slightly degrading full regeneration with near zero rank correlation $r=0.09$, confirming that shared LoRA updates warp early denoising velocities.
Splitting the same budget into $4$ two step online microgroups restores positive full regeneration rates of $72.5\%$ to $75.6\%$ at default late anchors and $69.4\%$ at $k=30$, lifting Spearman rank correlation into $[0.63,0.72]$ across backbones.
Even under a stricter matched pure training GPU hour comparison, where frozen prefix training executes more optimizer steps than in Section~\ref{sec:trajectory-results}, online microgroup synchronization still improves DrawBench EMA scores by $1.3\%$ on PickScore, $7.6\%$ on CLIPScore, and $2.2\%$ on joint alignment.

\section{Implementation and Taxonomy}
\label{app:protocol}
\begin{table}[t]
\centering
\begingroup
\footnotesize
\renewcommand{\arraystretch}{1.08}
\setlength{\tabcolsep}{7.0pt}
\setlength{\aboverulesep}{0pt}
\setlength{\belowrulesep}{0pt}
\setlength{\extrarowheight}{0.5pt}
\newcommand{\tsec}[1]{\rowcolor{black!4}\multicolumn{3}{l}{\rule{0pt}{1.85ex}\rule[-0.45ex]{0pt}{0pt}\scriptsize\sffamily\bfseries\textcolor{black!68}{#1}}\\}
\resizebox{\textwidth}{!}{%
\begin{tabular}{lcc}
\toprule[1.0pt]
\rowcolor{TableNavy!8}
\rule{0pt}{2.05ex}\rule[-0.6ex]{0pt}{0pt}\textbf{Configuration} & \textbf{SD3.5-M, 40 step, 512\textsuperscript{2}} & \textbf{Z-Image-Turbo, 9 step, 1024\textsuperscript{2}} \\
\midrule[0.7pt]
\tsec{Backbone \& Surrogate Calibration}
Latent dimension $d$ / CFG & $d=65{,}536$, CFG off at scale $1.0$, native & $d=262{,}144$, CFG off at scale $0.0$, shift $3.0$ \\
Anchor step $k$ / noise $\sigma_k$ & $k=35$, $\sigma_{35}=0.30$ & $k=8$, $\sigma_8\approx 0.273$ \\
Tweedie variance $s_k^2$, $32$ probes & $s_{35}^2=0.0303$, $<7$s initial & $s_8^2=0.0422$, $<7$s initial \\
\arrayrulecolor{black!22}\midrule[0.4pt]\arrayrulecolor{black}
\tsec{Optimization \& Dual Clipped Policy Surrogate}
LoRA adapter \& EMA & \multicolumn{2}{c}{Rank $32$, $\alpha=64$, BF16, EMA decay $\min((1+t)/(10+t),\,0.9)$} \\
Optimizer & \multicolumn{2}{c}{AdamW, LR $3\times10^{-4}$, $\beta=(0.9,0.999)$, weight decay $10^{-4}$} \\
Clipping \& probe radius & \multicolumn{2}{c}{$\varepsilon_{\rm clip}=0.25$, $d_{\rm dual}=3$, probe radius $\rho=0.10$} \\
\arrayrulecolor{black!22}\midrule[0.4pt]\arrayrulecolor{black}
\tsec{Microgroup Schedule \& Compute on 8 NVIDIA A100 80GB GPUs}
Per iteration microgroup loop & \multicolumn{2}{c}{$4$ groups of $32$ prompts: $128$ rollouts, $256$ probes, $8$ commits} \\
Training budget & $100$ iters specialist / $300$ iters joint & $100$ iters specialist \\
\rowcolor{benchmarkrow}
\flowppotable{} training compute & $11.45$ GPU h PickScore / $37.46$ GPU h joint & $54.20$ GPU h PickScore \\
\bottomrule[1.0pt]
\end{tabular}%
}
\endgroup
\caption{\textbf{Experimental configuration across both backbones.} Backbone setup, shared LoRA and optimizer hyperparameters, online microgroup schedule, and PickScore specialist or joint training compute on $8$ NVIDIA A100 80GB GPUs; all $15$ task runtimes appear in Figure~\ref{fig:all-training-rewards}.}
\label{tab:impl-setup}
\vspace{-2pt}
\end{table}

Table~\ref{tab:impl-setup} summarizes the backbone, optimizer, budget, and wall clock settings across all $15$ tasks on $8$ NVIDIA A100 80GB GPUs.
The $25{,}415$ prompt training pool merges deduplicated Pick-a-Pic v2~\citep{pickapic2023} and HPDv2~\citep{hpsv2_2023} training sets after removing all DrawBench and HPDv2 test prompts.
We tune \method{} hyperparameters once on a disjoint $200$ prompt validation split and hold them fixed across every task without test set selection; $s_k^2$ is calibrated once at $\theta_0$ in under $7$ seconds.

Both backbones retain their native noise schedules, latent scalings, and decoders, with Z-Image-Turbo built on decoupled distribution matching and reward enhanced distillation~\citep{liu2026decoupleddmd,jiang2026dmdr}.
Both backbones train and evaluate CFG free via Diffusers guidance scale $1.0$ on SD3.5-M and $0.0$ on distilled Z-Image-Turbo, while Table~\ref{tab:published-main} and Figure~\ref{fig:main}(b) also benchmark against the official CFG guided SD3.5-M reference at PickScore $22.34$.
All baselines are aligned with their official implementations and benchmark protocols: entries marked $^{\ddagger}$ in Table~\ref{tab:published-main} are taken directly from~\citet{diffusionopsd2026}, and all remaining baselines follow their official configurations on the shared prompt pool, LoRA rank, and $8$ GPU A100 hardware, with two stage distillation methods~\citep{danceopd2026,diffusionopd2026,flowopd2026} following their official second stage schedules.
Training GPU hours sum wall clock optimization across $8$ GPUs including calibration while excluding monitoring; on SD3.5-M PickScore, adding monitoring, endpoint evaluation, and transitions brings total runtime in Figure~\ref{fig:prefix-trajectory}(d) to $22.55$ GPU hours, and $300$ iteration joint alignment over $\mathrm{PickScore}/26+\mathrm{CLIPScore}+\mathrm{HPSv2.1}$ finishes in $37.46$ training GPU hours, running $1.6$ times faster than DiffusionOPSD v2 and $3.1$ times faster than DiffusionOPSD.

\subsection{Taxonomy and Compute}
\label{app:taxonomy}
\begin{table}[t]
\centering
\begingroup
\footnotesize
\renewcommand{\arraystretch}{1.01}
\setlength{\tabcolsep}{4.2pt}
\setlength{\aboverulesep}{0pt}
\setlength{\belowrulesep}{0pt}
\setlength{\extrarowheight}{0.3pt}
\resizebox{\textwidth}{!}{%
\begin{tabular}{>{\raggedright\arraybackslash}p{2.60cm}>{\raggedright\arraybackslash}p{1.95cm}>{\raggedright\arraybackslash}p{2.60cm}>{\raggedright\arraybackslash}p{2.65cm}>{\raggedright\arraybackslash}p{2.35cm}>{\raggedright\arraybackslash}p{3.05cm}}
\toprule[1.0pt]
\rowcolor{TableNavy!8}
\rule{0pt}{2.05ex}\rule[-0.6ex]{0pt}{0pt}\textbf{Method} & \textbf{Rollout Mode} & \textbf{Action Proposal} & \textbf{Credit Assignment} & \textbf{Variance Scale} & \textbf{Local Objective \& Sync} \\
\midrule[0.7pt]
FlowGRPO~\citep{flowgrpo2025} & Stochastic SDE & Isotropic SDE noise & Scalar trajectory group reward & Hand tuned SDE schedule & Trajectory step ratio clip, batch sync \\
Neighbor GRPO~\citep{neighborgrpo2026} & Deterministic ODE & Symmetric initial noise neighbor & Scalar trajectory group reward & Hand tuned neighbor bandwidth & Distance based contrastive clip, batch sync \\
FDFO~\citep{fdfo2026} & Perturbed sampler & Stochastic trajectory perturbation & Paired finite difference rollout & Fixed perturbation scale & Unclipped directional step, batch sync \\
DiffusionOPSD v2~\citep{diffusionopsd2026} & Deterministic ODE & Single step self teacher along $\nabla_z R$ & Zero step local proxy & Bounded target norm & Quadratic target MSE, batch sync \\
Self-OPD~\citep{selfopd2026} & SDE branch + ODE suffix & Stochastic SDE state branching & Multibranch ODE rollout ranking & SDE transition variance & Direction attenuated pull and push MSE, batch sync \\
\rowcolor{benchmarkrow}
\flowppotable{} & Deterministic ODE & Equiprobable antithetic $\pm B_i u_i$ & Verified ODE continuation $g_i$ & No tuning Jacobian trace $s_k^2$ & Coordinatewise dual clip PPO, microgroup sync \\
\bottomrule[1.0pt]
\end{tabular}%
}
\endgroup
\caption{\textbf{Taxonomy of flow RL formulations.} Rollout mode, proposal, credit, calibration, objective, and refresh.}
\label{tab:method-taxonomy}
\vspace{-3pt}
\end{table}

\begin{figure}[t]
\centering
\includegraphics[width=\textwidth]{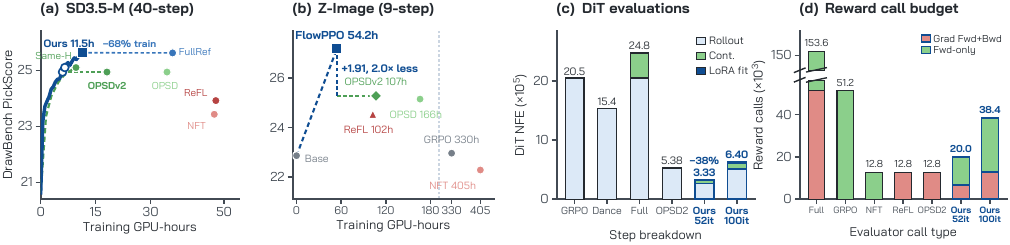}\par\vspace{-4pt}
\caption{\textbf{Wall clock efficiency and call accounting.} (a,b) PickScore versus compute on both backbones. (c) Backbone calls across rollout, continuation, and fitting. (d) Differentiable versus forward only calls.}
\label{fig:compute-accounting}
\vspace{-2pt}
\end{figure}
Group relative advantage normalization originates in language model reinforcement learning~\citep{shao2024deepseekmath}.
Recent flow alignment studies explore timestep reweighting and few step objectives~\citep{he2026tempflow,lin2026fewsteprl}, centered rewards and data regularization~\citep{zhu2026crd,ye2025ddrl}, and links to stochastic optimal control, score correction, and value gradients~\citep{zhao2025score,domingo2025adjoint,liu2025vggflow,frans2026guidance,yang2026diffcon}.
Sampling efficiency further depends on solver design~\citep{lu2025dpmsolver} and few step progressive, consistency, flow map, or distribution matching distillation~\citep{salimans2022progressive,song2023consistency,boffi2025flowmap,frans2025shortcut,geng2025mean,liu2024instaflow,yin2024dmd,yin2024dmd2}.
Fast deterministic and one step policies also extend to 4D video synthesis~\citep{lu2026see4d} and driving planning~\citep{liang2026vital}.

Table~\ref{tab:method-taxonomy} summarizes flow RL axes and Figure~\ref{fig:compute-accounting} breaks down DiT and reward calls; Table~\ref{tab:published-main} follows the official $15$ task protocol~\citep{diffusionopsd2026}, while Figure~\ref{fig:ablation-mechanism}(a) isolates proposals and objectives~\citep{neighborgrpo2026,fdfo2026} under matched prompts, LoRA rank, and schedules.

On SD3.5-M at $k=35$, as shown in Figures~\ref{fig:compute-accounting}(c,d), Equation~\eqref{eq:anchored-action} shifts $\bar x_{36}$ affinely with zero extra DiT calls, requiring only $4$ suffix Euler steps per branch.
Under official configurations at the $52$ iteration DrawBench match point, \method{} cuts DiT evaluations by $38\%$ versus official DiffusionOPSD v2, $78\%$ versus second stage DanceOPD, and $84\%$ versus FlowGRPO; across full $100$ iteration runs, it uses $3.9$ times fewer DiT evaluations and fourfold fewer reward calls than full batch refresh, with exact counts in Figures~\ref{fig:compute-accounting}(c,d).
Verifying both antithetic continuations adds $25.6\text{k}$ forward only reward calls, bringing $100$ iteration calls to $38.4\text{k}$ versus $12.8\text{k}$ for DiffusionNFT, ReFL, and DiffusionOPSD v2 yet below FlowGRPO's $51.2\text{k}$ and full batch refresh's $153.6\text{k}$; differentiable calls stay at $12.8\text{k}$, and forward only reward passes add minimal overhead next to $40$ step DiT rollouts or backprop.
Under the identical codebase $12{,}800$ trajectory harness in Figure~\ref{fig:compute-accounting}(a), \method{} still outperforms same harness DiffusionOPSD v2 by $2.2\%$ and proposal MSE by $1.9\%$ in EMA PickScore while matching its peak $1.46$ times faster with $32\%$ fewer DiT evaluations.

\section{Theory and Calibration}
\subsection{Tweedie Scale Calibration}
\label{app:identity}
Under the linear flow matching interpolant $x_\sigma=(1-\sigma)x_0+\sigma\epsilon$ with $\epsilon\sim\mathcal N(0,I)$ and $0<\sigma<1$, the exact conditional posterior mean $m(x_\sigma,c)=\E[x_0\mid x_\sigma,c]$ satisfies Tweedie's covariance identity~\citep{tweedie2011}:
\begin{equation}
 \operatorname{Cov}(x_0\mid x_\sigma,c)
 =\frac{\sigma^2}{1-\sigma}
   \nabla_{x_\sigma}m(x_\sigma,c).
 \label{eq:tweedie}
\end{equation}
Writing $\alpha=1-\sigma$, the Gaussian transition likelihood of $x_\sigma$ given $x_0$ is proportional to $\exp[-\|x_\sigma-\alpha x_0\|_2^2/(2\sigma^2)]$; differentiating $m_r(x_\sigma,c)=\E[x_{0,r}\mid x_\sigma,c]$ with respect to $x_{\sigma,j}$ yields
\begin{align}
 \frac{\partial m_r(x_\sigma,c)}{\partial x_{\sigma,j}}
 &=\operatorname{Cov}\left(x_{0,r},
       -\frac{x_{\sigma,j}-\alpha x_{0,j}}{\sigma^2}\,\middle|\,x_\sigma,c\right)\\
 &=\frac{\alpha}{\sigma^2}\operatorname{Cov}(x_{0,r},x_{0,j}\mid x_\sigma,c),
\end{align}
establishing Equation~\eqref{eq:tweedie}.
Under exact flow matching, $v(x_\sigma,\sigma,c)=\E[\epsilon-x_0\mid x_\sigma,c]$ satisfies $x_\sigma-\sigma v(x_\sigma,\sigma,c)=m(x_\sigma,c)$.
Evaluating $\mu_{\theta_0}$ on ODE states and compressing $\nabla_x\mu_{\theta_0}$ via $M=32$ Hutchinson probes $\xi_i\sim\mathcal N(0,I)$ with $s_k^2=\operatorname{median}_{1\le i\le M}\max(\hat s_{i,k}^2,10^{-6})$ gives a Tweedie scale initializer.

Empirically, all $32$ Hutchinson draws $\hat s_{i,k}^2$ are strictly positive and tightly concentrated without fallback clamping on both backbones.
On SD3.5-M at $k=35$ and $\sigma_{35}=0.30$, estimates center at median $0.0303$ with interquartile range $[0.0240,0.0360]$ and normalized Jacobian contraction $0.236$; on Z-Image-Turbo at $k=8$ and $\sigma_8\approx0.273$, they center at $0.0422$ with interquartile range $[0.0378,0.0448]$ and normalized trace $0.413$.
Because $s_k^2$ enters the log ratio in Equation~\eqref{eq:ratio} and scales the coordinate clipping threshold $\sqrt{2s_k^2\log(1+\varepsilon_{\rm clip})}$, this initial trace rule places the surrogate variance $s_k^2$ inside $[0.03,0.045]$, corresponding to effective thresholds near $0.12$ to $0.14$ across backbones and latent dimensions.

\subsection{Proof of \texorpdfstring{Proposition~\ref{prop:local-ascent}}{Proposition 1}}
\label{app:local}
Fix pair $i$ and write $a_{i,b}=\bar\mu_i+bB_i u_i$, $\delta_{i,j}=\mu_{\theta,i,j}-\bar\mu_{i,j}$, and $A_{i,b}=b A_i$ with $A_i=g_i/G$, $G>0$, and $\|u_i\|_2=1$.
Under $p_{\bar\theta}(\cdot\mid\bar x_{k,i},c_i)=\mathcal N(\bar\mu_i,s_k^2I)$, symmetry around $\bar\mu_i$ gives equal reference density $p_{\bar\theta}(a_{i,+}\mid\bar x_{k,i},c_i)=p_{\bar\theta}(a_{i,-}\mid\bar x_{k,i},c_i)$.
Applying the fundamental theorem of calculus to $\phi_i(t)=\widetilde R_i(\bar\mu_i+t u_i)$ over $[-B_i,B_i]$ yields the exact identity
\begin{align}
 g_i&=\tfrac12\big[\phi_i(B_i)-\phi_i(-B_i)\big]
 =\frac{B_i}{2}\int_{-1}^{1}\phi_i'(\tau B_i)\,d\tau \nonumber\\
 &=B_i\big\langle\overline{\nabla}_\mu\widetilde R_i(\bar\mu_i;B_i,u_i),\,u_i\big\rangle.
\end{align}
Substituting $a_{i,b,j}-\bar\mu_{i,j}=bB_i u_{i,j}$ into Equation~\eqref{eq:ratio} yields $\ell_{i,b,j}(\theta)=\frac{bB_i u_{i,j}\delta_{i,j}}{s_k^2}-\frac{\delta_{i,j}^2}{2s_k^2}$.
Because $\varepsilon_{\rm clip}=0.25>0$ and $d_{\rm dual}=3>1$ satisfy $\log(1+\varepsilon_{\rm clip})<|\log(1-\varepsilon_{\rm clip})|<\log d_{\rm dual}$, across the open neighborhood $\mathcal U_i=\{\delta_i\in\R^d\mid\frac{B_i|u_{i,j}||\delta_{i,j}|}{s_k^2}+\frac{\delta_{i,j}^2}{2s_k^2}<\log(1+\varepsilon_{\rm clip})\ \forall j\}$ of $\delta_i=0$, both branches satisfy $1-\varepsilon_{\rm clip}<q_{i,b,j}(\theta)<1+\varepsilon_{\rm clip}$ and $\Psi(q_{i,b,j},A_{i,b})=q_{i,b,j}A_{i,b}$, giving the hyperbolic factorization
\begin{equation}
 \sum_{b\in\{-1,+1\}}\Psi(q_{i,b,j}(\theta),A_{i,b})
 =2A_i\exp\!\left(-\frac{\delta_{i,j}^2}{2s_k^2}\right)\sinh\!\left(\frac{B_i u_{i,j}\delta_{i,j}}{s_k^2}\right).
 \label{eq:hyperbolic-sum}
\end{equation}
Because Equation~\eqref{eq:loss} sums additively over coordinates $j$ and Equation~\eqref{eq:hyperbolic-sum} is smooth and strictly odd in $\delta_{i,j}$ for any unit vector $u_i\in\R^d$, all off diagonal second derivatives vanish identically and each diagonal second derivative vanishes at $\delta_{i,j}=0$, establishing $\nabla^2_{\mu_{\theta,i}}\mathcal L(\theta)\big|_{\bar\mu_i}=0$.
Differentiating Equation~\eqref{eq:hyperbolic-sum} at $\delta_i=0$ yields
\begin{equation}
 -\frac{\partial\mathcal L(\theta)}{\partial\mu_{\theta,i,j}}\Big|_{\bar\mu_i}
 =\frac{1}{2Nd}\cdot\frac{2A_i B_i u_{i,j}}{s_k^2}
 =\frac{g_i B_i}{N G d s_k^2}\,u_{i,j},
\end{equation}
establishing Equation~\eqref{eq:local-ascent}.
Taking its inner product with $\overline{\nabla}_\mu\widetilde R_i(\bar\mu_i;B_i,u_i)$ gives
\begin{equation}
 \Big\langle-\nabla_{\mu_{\theta,i}}\mathcal L(\theta)\Big|_{\bar\mu_i},\,
 \overline{\nabla}_\mu\widetilde R_i(\bar\mu_i;B_i,u_i)\Big\rangle
 =\frac{g_i^2}{N G d s_k^2}>0
\end{equation}
when $g_i\neq0$ with zero truncation error.
Moreover, if $\phi_i$ is three times continuously differentiable on $[-B_i,B_i]$ with $|\phi_i'''(t)|\le M_{3,i}$, Taylor expansion around $t=0$ gives $g_i-B_i\phi_i'(0)=\frac{B_i^3}{12}[\phi_i'''(\zeta_+)+\phi_i'''(\zeta_-)]$, which implies $|g_i-B_i\langle\nabla_\mu\widetilde R_i(\bar\mu_i),u_i\rangle|\le\frac16 M_{3,i}B_i^3$.
When $|g_i|>\frac16 M_{3,i}B_i^3$, $g_i$ and $\langle\nabla_\mu\widetilde R_i(\bar\mu_i),u_i\rangle$ share the same strict sign and satisfy
\begin{equation}
 \Big\langle-\nabla_{\mu_{\theta,i}}\mathcal L(\theta)\Big|_{\bar\mu_i},\,
 \nabla_\mu\widetilde R_i(\bar\mu_i)\Big\rangle
 \ge\frac{|g_i|\big(|g_i|-\tfrac16 M_{3,i}B_i^3\big)}{N G d s_k^2}>0.
\end{equation}

Next, consider $\mu_{\theta,i}\neq\bar\mu_i$ with $g_i\neq0$.
Let $b^*=\operatorname{sign}(g_i)$ denote the winning branch with $A_{i,b^*}=|g_i|/G>0$ and $-b^*$ the losing branch with $A_{i,-b^*}=-|g_i|/G<0$, and write $\hat\delta_{i,j}=\operatorname{sign}(g_i u_{i,j})(\mu_{\theta,i,j}-\bar\mu_{i,j})$.
Substituting $\mu_{\theta,i,j}-\bar\mu_{i,j}=\operatorname{sign}(g_i u_{i,j})\hat\delta_{i,j}$ into Equation~\eqref{eq:ratio} yields
\begin{equation}
 \ell_{i,b^*,j}=\frac{2B_i|u_{i,j}|\hat\delta_{i,j}-\hat\delta_{i,j}^2}{2s_k^2},\quad
 \ell_{i,-b^*,j}=\frac{-2B_i|u_{i,j}|\hat\delta_{i,j}-\hat\delta_{i,j}^2}{2s_k^2}.
\end{equation}
When $B_i^2u_{i,j}^2>2s_k^2\log(1+\varepsilon_{\rm clip})$, the winning ratio obeys $q_{i,b^*,j}>1+\varepsilon_{\rm clip}$ on $\hat\delta_{i,j}\in(\delta_{i,j}^{\rm win,-},\delta_{i,j}^{\rm win,+})$ with
\begin{equation}
 \delta_{i,j}^{\rm win,\pm}=B_i|u_{i,j}|\pm\sqrt{B_i^2u_{i,j}^2-2s_k^2\log(1+\varepsilon_{\rm clip})}.
\end{equation}
At the same time, for outward displacement $\hat\delta_{i,j}>0$, the losing ratio satisfies $q_{i,-b^*,j}<1-\varepsilon_{\rm clip}$, where $\Psi(q,A)=(1-\varepsilon_{\rm clip})A$ is constant for $A<0$, across all $\hat\delta_{i,j}>\delta_{i,j}^{\rm lose,-}$ with
\begin{equation}
 \delta_{i,j}^{\rm lose,-}=\sqrt{B_i^2u_{i,j}^2+2s_k^2|\log(1-\varepsilon_{\rm clip})|}-B_i|u_{i,j}|.
\end{equation}
Because $|\log(1-\varepsilon_{\rm clip})|<3\log(1+\varepsilon_{\rm clip})$ at $\varepsilon_{\rm clip}=0.25$, the condition $B_i^2u_{i,j}^2>2s_k^2\log(1+\varepsilon_{\rm clip})$ implies $\delta_{i,j}^{\rm lose,-}<B_i|u_{i,j}|<\delta_{i,j}^{\rm win,+}$.
Setting $\delta_{i,j}^{\rm sat}=\max(\delta_{i,j}^{\rm win,-},\delta_{i,j}^{\rm lose,-})\le\frac{2s_k^2|\log(1-\varepsilon_{\rm clip})|}{B_i|u_{i,j}|}$, both branches simultaneously have zero derivative across the nonempty open interval $\hat\delta_{i,j}\in(\delta_{i,j}^{\rm sat},\delta_{i,j}^{\rm win,+})$, giving $\partial\mathcal L(\theta)/\partial\mu_{\theta,i,j}=0$.
Finally, under reverse drift $\hat\delta_{i,j}<0$ toward $a_{i,-b^*,j}$, $-\hat\delta_{i,j}>0$ increases $\ell_{i,-b^*,j}$, and when $B_i^2u_{i,j}^2>2s_k^2\log d_{\rm dual}$, the dual floor $q_{i,-b^*,j}>d_{\rm dual}$ zeroes $\partial\Psi(q_{i,-b^*,j},A_{i,-b^*})/\partial\mu_{\theta,i,j}=0$ across $-\hat\delta_{i,j}\in(\delta_{i,j}^{\rm dual,-},\delta_{i,j}^{\rm dual,+})$ with $\delta_{i,j}^{\rm dual,\pm}=B_i|u_{i,j}|\pm\sqrt{B_i^2u_{i,j}^2-2s_k^2\log d_{\rm dual}}$.

\subsection{Surrogate KL and Latent Basis}
\label{app:joint-surrogate}
At a fixed denoising state with $\delta=\mu_\theta-\bar\mu$ and variance $s_k^2$, we track the normalized surrogate divergence
\begin{equation}
 \bar D_{\rm KL}(p_{\bar\theta}\Vert p_\theta)
 =\frac{1}{d}\sum_{j=1}^{d}\frac{\delta_j^2}{2s_k^2},
 \label{eq:joint-kl}
\end{equation}
which remains scale consistent across the fourfold latent dimension jump from $512^2$ SD3.5-M to $1024^2$ Z-Image-Turbo.
In Figure~\ref{fig:ablation-mechanism}(b), \method{} operates at $\bar D_{\rm KL}=0.0116$ nats, corresponding to RMS shift $|\delta_j|/s_k\approx0.15$.
By Proposition~\ref{prop:local-ascent}, coordinatewise saturation activates where $B_i^2 u_{i,j}^2>2s_k^2\log(1+\varepsilon_{\rm clip})$.
Across the SD3.5-M VAE latent grid, the clipped coordinates, with $0.25\%$ positive and $0.002\%$ negative, concentrate heavily on structure: $81.4\%$ fall within the top $15\%$ high contrast foreground contours, yielding a spatial Gini coefficient of $0.74$ that is $9.3$ times higher than isotropic noise.
Basis controls in Figure~\ref{fig:ablation-clipping}(b) confirm this locality: channel rotation preserves clipping within $0.3\%$ of PickScore, whereas global mixing delocalizes $\E[(Qu_i)_j^2]=1/d$ below threshold, extinguishing clipping and dropping PickScore by $1.8\%$.

\section{Mechanism Ablations}
\label{app:mechanism}
\label{app:trajectory-study}
\begin{table}[t]
\centering
\begingroup
\footnotesize
\renewcommand{\arraystretch}{0.95}
\setlength{\tabcolsep}{4.8pt}
\setlength{\aboverulesep}{0pt}
\setlength{\belowrulesep}{0pt}
\setlength{\extrarowheight}{0.2pt}
\newcommand{\tdash}{\textcolor{black!35}{--}}
\newcommand{\tseca}[1]{\rowcolor{black!4}\multicolumn{3}{l}{\rule{0pt}{1.8ex}\rule[-0.4ex]{0pt}{0pt}\scriptsize\sffamily\bfseries\textcolor{black!68}{#1}}\\}
\newcommand{\tsecb}[1]{\rowcolor{black!4}\multicolumn{2}{l}{\rule{0pt}{1.8ex}\rule[-0.4ex]{0pt}{0pt}\scriptsize\sffamily\bfseries\textcolor{black!68}{#1}}\\}
\begin{minipage}[t]{0.495\textwidth}
\vspace{0pt}
\centering
\resizebox{\linewidth}{!}{%
\begin{tabular}{lrr}
\toprule[1.0pt]
\rowcolor{TableNavy!8}
\rule{0pt}{2.0ex}\rule[-0.55ex]{0pt}{0pt}\textbf{Probe \& Anchor Setting} & \textbf{Diag., \%} & \textbf{$\Delta$ PickScore} \\
\midrule[0.7pt]
\tseca{Probe radius $\rho$ on SD3.5-M at $k=35$; Diag.: sign agree}
$\rho=0.01$ & 99.2 & \tdash \\
$\rho=0.05$ & 96.9 & $-2.2\%$ \\
\rowcolor{benchmarkrow}
$\rho=0.10$, default & 93.8 & 0.0\% \\
$\rho=0.20$ & 86.7 & $-2.4\%$ \\
\arrayrulecolor{black!22}\midrule[0.4pt]\arrayrulecolor{black}
\tseca{Anchor step $k$ on SD3.5-M; Diag.: sign reversal}
$k=39$, final step & 9.4 & \tdash \\
$k=38$ & 14.8 & $-0.3\%$ \\
\rowcolor{benchmarkrow}
$k=35$, default & 23.4 & 0.0\% \\
$k=30$, $+32\%$ wall clock & 31.2 & $-0.9\%$ \\
\arrayrulecolor{black!22}\midrule[0.4pt]\arrayrulecolor{black}
\tseca{Anchor step $k$ on Z-Image-Turbo; Diag.: sign reversal}
\rowcolor{benchmarkrow}
$k=8$, default & 18.7 & 0.0\% \\
$k=7$ & 21.1 & $-0.2\%$ \\
$k=6$ & 24.2 & $-1.0\%$ \\
\bottomrule[1.0pt]
\end{tabular}%
}
\end{minipage}\hfill
\begin{minipage}[t]{0.48\textwidth}
\vspace{0pt}
\centering
\renewcommand{\arraystretch}{1.115}
\resizebox{\linewidth}{!}{%
\begin{tabular}{lr}
\toprule[1.0pt]
\rowcolor{TableNavy!8}
\rule{0pt}{2.0ex}\rule[-0.55ex]{0pt}{0pt}\textbf{Variance \& Surrogate Setting} & \textbf{$\Delta$ PickScore} \\
\midrule[0.7pt]
\tsecb{Variance scale $s_{35}^2$ on SD3.5-M PickScore}
\rowcolor{benchmarkrow}
Tweedie $s_{35}^2=0.0303$, default & 0.0\% \\
Grid searched $s^2=0.03$ & $\le 0.1\%$ \\
Quartered / quadrupled $s_{35}^2$ & $-2.3\%$ / $-3.2\%$ \\
Schedule $\tilde s_{35}^2=0.129$ only & $-3.3\%$ \\
Uncalibrated $s^2=1$, scaled LR & $-5.7\%$ \\
Uncalibrated $s^2=1$, default LR & $-27.1\%$ \\
Empirical batch var., $s^2\approx 1.08$ & $-24.8\%$ \\
\arrayrulecolor{black!22}\midrule[0.4pt]\arrayrulecolor{black}
\tsecb{Surrogate sweeps at matched compute}
Linear KL, $\lambda\in\{0.25,1,4\}$ & $-1.1\%$ to $-3.9\%$ \\
AWR, $\tau\in\{0.5,1,2\}$ & $-1.8\%$ to $-3.6\%$ \\
Sym.\ log cap, $c=0.25$ / $2$ & $-3.0\%$ / $-6.7\%$ \\
Sym.\ log cap, $c=5$ & div.\ at iter $47$ \\
\bottomrule[1.0pt]
\end{tabular}%
}
\end{minipage}
\endgroup
\caption{\textbf{Controlled sensitivity sweeps on SD3.5-M PickScore and Z-Image-Turbo anchors.} Each row varies one axis with other \method{} components fixed; $\Delta$ PickScore is relative EMA change versus the highlighted default, and dashes mark diagnostic only checks without full $100$ iteration retraining.}
\label{tab:ablation-sweeps}
\vspace{-1pt}
\end{table}
All ablations in Figures~\ref{fig:prefix-trajectory}(d),~\ref{fig:ablation-mechanism}(a), and~\ref{fig:ablation-clipping}(a,b) share SD3.5-M initialization $\theta_0$ on PickScore over $100$ iterations and $800$ commits in Table~\ref{tab:ablation-sweeps}.

\noindent\textbf{Clipping and gradient diagnostics.}
Removing PPO clipping replaces $H(q,A)$ with $qA$ while keeping the dual floor; removing dual clipping omits the floor; removing both leaves $qA$; linear fitting replaces $\Psi(q,A)$ with $A\ell$.
In Figure~\ref{fig:ablation-clipping}(a), unclipped positive branches incur an $18.8\%$ spike rate, whereas \method{} eliminates spikes by truncating tail ratios on step two, moderating clean prediction shift to $0.61$ relative $\ell_2$ and $0.71$ cosine similarity.
Dropping one bound diverges at $6$ or $16$ iterations versus $50$ for both, as clipping one side breaks antisymmetric $\sinh$ cancellation and leaves the exponential branch unopposed.

\noindent\textbf{Probe radius and sign reversal decomposition.}
Comparing $g_i$ against $\langle\nabla_\mu\widetilde R_i(\bar\mu_i),u_i\rangle$ across $\rho\in\{0.01,0.05,0.10,0.20\}$ in Table~\ref{tab:ablation-sweeps} shows $\rho=0.10$ keeps $93.8\%$ sign agreement while beating $\rho=0.05$ and $\rho=0.20$ by at least $2.2\%$.
With reversal defined as $g_i<0$ despite $B_i\|h_i\|_2>0$, Equation~\eqref{eq:action} reduces at $k=K-1$ to $F_{\bar\theta}(a)=a$, isolating VAE and reward curvature at $9.4\%$ on SD3.5-M $k=39$ and $18.7\%$ on Z-Image-Turbo $k=8$.
Earlier anchors compound DiT curvature; moving SD3.5-M from $k=35$ to $k=30$ adds $20\%$ DiT calls, from $6{,}400$ to $7{,}680$ over $9$ suffix steps, and $32\%$ wall clock time, making $k=35$ and $k=8$ optimal.

\noindent\textbf{Variance, proposal, and schedule controls.}
Table~\ref{tab:ablation-sweeps} shows initial Tweedie calibration matches grid searched $s^2=0.03$ within $0.1\%$, while uncalibrated scales degrade sharply.
Setting $s^2=1$ raises $2s^2\log(1+\varepsilon_{\rm clip})$ by $1/s_{35}^2\approx 33$, so even scaling AdamW LR by $33$ leaves $0.00\%$ clipped on step two and drops PickScore by $5.7\%$.
In Figure~\ref{fig:ablation-mechanism}(a), initial noise neighbors~\citep{neighborgrpo2026} or random directions~\citep{fdfo2026} lose $6.6\%$ to $24.7\%$, differentiating at $\bar\mu_i$ instead of $\bar z_i$ drops $0.9\%$, and the zero step proxy drops $13.6\%$, or $7.0\%$ on SD3.5-M and $9.5\%$ on Z-Image-Turbo after one step Euler Jacobian projection, while microgroup sync lifts winner MSE by $0.5\%$ over batch sync.
In Figure~\ref{fig:prefix-trajectory}(d), full refresh recomputes $128$ paths four times per iteration, midpoint updates after step $4$, and halved refresh runs two $4$ step rounds.

\vspace{-3pt}
\section{Objective and KL Analysis}
\label{app:matched}
\label{app:displacement}
\begingroup
\setlength{\abovedisplayskip}{4pt plus 1pt minus 1pt}
\setlength{\belowdisplayskip}{4pt plus 1pt minus 1pt}
We compare \method{} against alternative local surrogates under identical terminal gradient proposals, continuation rewards, and online microgroup sync~\citep{schulman2016gae,achiam2017constrained,engstrom2020implementation,andrychowicz2021matters}.
Let $\eta_i=(a_{i,+}-a_{i,-})/2$, $\delta_i=\mu_{\theta,i}-\bar\mu_i$, $A_i=g_i/G$, and $\ell_{i,b,j}=\log q_{i,b,j}$.
Winner MSE selects the higher reward branch and minimizes
\begin{equation}
 \mathcal L_{\rm win}=\frac{1}{Nd}\sum_{i,j}
 \frac{|A_i|}{2s_k^2}
 \big(\delta_{i,j}-\operatorname{sign}(A_i)\eta_{i,j}\big)^2,
\end{equation}
matching Equation~\eqref{eq:loss} at $\bar\mu_i$ while replacing saturation with uniform quadratic curvature.
Advantage weighted regression with temperature $\tau$ sets $w_i=\operatorname{sigmoid}(2A_i/\tau)$ to minimize
\begin{equation}
 \mathcal L_{\rm AWR}=\frac{1}{Nd}\sum_{i,j}
 \frac{w_i(\delta_{i,j}-\eta_{i,j})^2+(1-w_i)(\delta_{i,j}+\eta_{i,j})^2}{2s_k^2},
\end{equation}
while proposal MSE sets $w_i=1$.
Symmetric log ratio capping omits PPO and dual clipping and bounds each log ratio at threshold $c$ via
\begin{equation}
 \mathcal L_{\rm cap}=-\frac{1}{2Nd}\sum_{i,j} A_i
 \left[e^{\clip(\ell_{i,+,j},-c,c)}-e^{\clip(\ell_{i,-,j},-c,c)}\right],
\end{equation}
and linear KL pairs a linear advantage term with an analytical Gaussian KL penalty of weight $\lambda$:
\begin{equation}
 \mathcal L_{\rm lin\text{-}KL}=\frac{1}{Nd}\sum_{i,j}
 \left[-\frac{A_i\eta_{i,j}\delta_{i,j}}{s_k^2}
 +\lambda\frac{\delta_{i,j}^2}{2s_k^2}\right].
\end{equation}
Across Table~\ref{tab:ablation-sweeps}, \method{} beats every tuned alternative by at least $1.1\%$ in PickScore, removing three limits of zero step MSE baselines: unverified gradient inversion, second step Hessian drag at larger KL budgets, and batch prefix drift.

\begin{figure}[t]
\centering
\includegraphics[width=\textwidth]{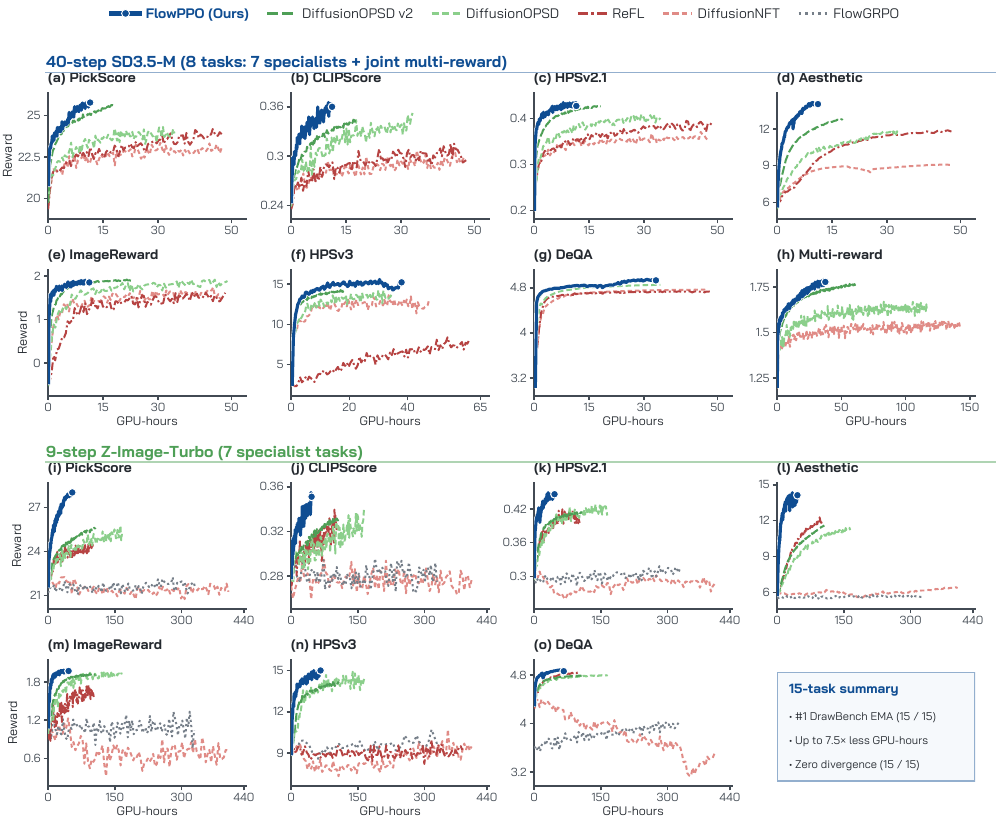}\par\vspace{-2pt}
\caption{\textbf{Training reward trajectories against wall clock compute across all $15$ tasks.} Top: SD3.5-M specialists and joint alignment; bottom: Z-Image-Turbo specialists on DrawBench.}
\label{fig:all-training-rewards}
\vspace{-2pt}
\end{figure}
\noindent\textbf{Second step orthogonal cancellation and KL scaling.}
Decomposing $\delta_i=\mu_{\theta,i}-\bar\mu_i=\delta_{i,\parallel}u_i+\delta_{i,\perp}$ with $\delta_{i,\perp}\perp u_i$ clarifies why quadratic surrogates stall on step two.
With $\eta_i=B_i u_i$, quadratic losses $\mathcal L_{\rm win}$, $\mathcal L_{\rm AWR}$, and $\mathcal L_{\rm lin\text{-}KL}$ carry constant isotropic Hessians $\frac{\gamma_i}{Nds_k^2}I_d$ with $\gamma_i\in\{|A_i|,1,\lambda\}$, exerting first order restoring drag $-\frac{\gamma_i}{Nds_k^2}\langle\delta_{i,\perp},w\rangle$ along $w\in u_i^\perp$ against cross sample first step LoRA updates.
Differentiating the unclipped hyperbolic sum in Equation~\eqref{eq:hyperbolic-sum} instead yields
\begin{equation}
 -\frac{\partial\mathcal L(\theta)}{\partial\mu_{\theta,i,j}}
 =\frac{A_i B_i u_{i,j}}{Nds_k^2}
 \left[1+\frac{B_i^2 u_{i,j}^2-3s_k^2}{2s_k^4}\delta_{i,j}^2
 +O(\delta_{i,j}^4)\right],
\end{equation}
so projecting onto $w\in u_i^\perp$ cancels zeroth and first order $O(\|\delta_{i,\perp}\|_2)$ drag via $\langle u_i,w\rangle=0$ and $\nabla^2_{\mu_{\theta,i}}\mathcal L\big|_{\bar\mu_i}=0$, leaving second order coupling while clipping bounds outliers along $u_i$.
Empirically, \method{} and winner MSE match within $1.2\%$ in step one gradient norm, yet in Figure~\ref{fig:ablation-mechanism}(b) orthogonal drag caps winner MSE step two KL growth at $1.26$ versus $2.31$ for \method{} at $\bar D_{\rm KL}=0.0116$ nats, while AWR and linear KL stall near $10^{-3}$ nats and symmetric capping exceeds $0.13$ nats.
Pushing winner MSE and linear KL into \method{}'s KL regime, denoted Win-M and Lin-M, lowers EMA PickScore by $2.4\%$ to $2.9\%$ and held out HPSv3 by $14.5\%$ to $18.5\%$; in the $20$ iteration matched KL sweeps of Figures~\ref{fig:ablation-clipping}(c,d), sevenfold scaling widens \method{}'s PickScore lead to $1.7\%$ to $6.9\%$ and held out gains to $0.5\%$ to $2.1\%$, while quadratic losses drop up to $40.5\%$ in HPSv3.
\endgroup

\vspace{-2pt}
\section{Aggregate Metrics and Curves}
\label{app:source-aggregate}
\label{app:all-training-curves}
Figure~\ref{fig:main}(a) normalizes Z-Image-Turbo gains across PickScore, CLIPScore, HPSv2.1, and Aesthetic over $101$ points on a piecewise nonlinear horizontal scale, cutting compute $3.6$ times versus DiffusionOPSD and $2.3$ times versus DiffusionOPSD v2 with $38\%$ higher peak gain; see Figure~\ref{fig:compute-accounting}(b) for PickScore.
Figures~\ref{fig:main}(b,c) normalize base to $0$ and \method{} to $1.00$ via $(R-R_{\rm base})/(R_{\rm ours}-R_{\rm base})$, Figure~\ref{fig:main}(d) aggregates Figure~\ref{fig:generalization-human}, and Figure~\ref{fig:all-training-rewards} plots all $15$ trajectories.

\endgroup

\FloatBarrier
\clearpage
\setlength{\bibsep}{2.0pt plus 0.4pt minus 0.4pt}
\bibliography{references}
\bibliographystyle{report-references}

\end{document}